\documentclass{article}
\ifdefined\XeTeXversion
  \usepackage[OT1]{fontenc}
\fi

\PassOptionsToPackage{table}{xcolor}

\usepackage{microtype}
\usepackage{graphicx}
\graphicspath{{figure/}}
\usepackage{subcaption}
\usepackage{booktabs}
\usepackage{multirow}
\usepackage{enumitem}
\usepackage{calc}
\usepackage{etoc}
\usepackage{etoolbox}
\usepackage{xcolor}
\newcommand{\std}[1]{\textsubscript{\textcolor{black!70}{\textpm#1}}}
\definecolor{ours}{HTML}{EAF1F8}
\definecolor{bestbl}{HTML}{E6E6E6}
\definecolor{accent}{HTML}{1F4E79}
\definecolor{gain}{HTML}{2E7D4F}
\newcommand{\yes}{\textcolor{gain}{\ensuremath{\checkmark}}}
\newcommand{\no}{\textcolor{black!35}{\ensuremath{\times}}}
\newcommand{\kk}[1]{{\color{black!60}#1}}
\newcommand{\bbname}[1]{\textcolor{accent}{\textbf{\textsc{#1}}}}
\newcommand{\impl}[1]{\textcolor{gain}{\textit{#1}}}
\newcommand{\impv}[1]{\textcolor{gain}{\textit{#1}}}

\usepackage{hyperref}
\makeatletter\let\paperorigaddcontentsline\addcontentsline\makeatother

\usepackage[preprint]{icml2026}
\ifdefined\ispreprint
  \hypersetup{pdfsubject={Preprint}}
\fi

\usepackage{amsmath}
\usepackage{amssymb}
\usepackage{mathtools}
\usepackage{amsthm}

\usepackage[capitalize,noabbrev]{cleveref}

\theoremstyle{plain}
\newtheorem{proposition}{Proposition}

\newcommand{\Ind}{\mathbb{I}}
\newcommand{\sg}{\operatorname{sg}}
\newcommand{\Lce}{\mathcal{L}_{\mathrm{CE}}}

\icmltitlerunning{Across the Beam, Along the Path: Learning to Survive Beam Search}
\begin{document}
\etocdepthtag.toc{mtmain}
\twocolumn[
  \icmltitle{Across the Beam, Along the Path:\texorpdfstring{\\}{ }Learning to Survive Beam Search in Generative Recommendation}
  \icmlsetsymbol{equal}{*}
  \ifdefined\ispreprint
    \icmlsetsymbol{intern}{\textdaggerdbl}
    \icmlsetsymbol{corr}{\textdagger}
    \icmlsetsymbol{ruc}{1}
    \icmlsetsymbol{tencent}{2}
  \fi
  \begin{icmlauthorlist}
    \ifdefined\ispreprint
      \icmlauthor{Zishang Chen}{ruc,equal,intern}\hspace{0.45em}
      \icmlauthor{Chunhao Tian}{ruc,equal,intern}\hspace{0.45em}
    \else
      \icmlauthor{Zishang Chen}{equal,ruc}\hspace{0.45em}
      \icmlauthor{Chunhao Tian}{equal,ruc}\hspace{0.45em}
    \fi
    \icmlauthor{Caihua Yang}{tencent}\hspace{0.45em}
    \icmlauthor{Shoujun Liu}{tencent}\hspace{0.45em}
    \icmlauthor{Wei Wang}{tencent}\hspace{0.45em}
    \icmlauthor{Haijie Gu}{tencent}\hspace{0.45em}
    \ifdefined\ispreprint
      \icmlauthor{Qi Qi}{ruc,corr}
      \par\vspace{3pt}
      {\small
       \textsuperscript{1}Gaoling School of Artificial Intelligence, Renmin University of China, Beijing, China\\[1pt]
       \textsuperscript{2}Tencent Inc., Shenzhen, Guangdong, China\par}
      \vspace{2pt}
      {\fontsize{8}{10}\selectfont\ttfamily
       \mbox{\{\href{mailto:zishangchen@ruc.edu.cn}{zishangchen},%
               \href{mailto:tianchunhao@ruc.edu.cn}{tianchunhao},%
               \href{mailto:qi.qi@ruc.edu.cn}{qi.qi}\}@ruc.edu.cn}%
       \qquad
       \mbox{\{\href{mailto:caihuayang@tencent.com}{caihuayang},%
               \href{mailto:aldenliu@tencent.com}{aldenliu},%
               \href{mailto:pierrowang@tencent.com}{pierrowang},%
               \href{mailto:jerrickgu@tencent.com}{jerrickgu}\}@tencent.com}}
    \else
      \icmlauthor{Qi Qi}{ruc}
    \fi
  \end{icmlauthorlist}
  \ifdefined\ispreprint\else
    \icmlaffiliation{ruc}{Gaoling School of Artificial Intelligence,
      Renmin University of China, Beijing, China.}
    \icmlaffiliation{tencent}{Tencent Inc., Shenzhen, Guangdong, China}
  \fi
  \icmlcorrespondingauthor{Qi~Qi\nobreak}{\href{mailto:qi.qi@ruc.edu.cn}{qi.qi@ruc.edu.cn}}
  \icmlkeywords{Generative Recommendation, Beam Search, Sequence Optimization}
  \vskip 0.12in
]
\ifdefined\ispreprint
  \begingroup
  \patchcmd{\printAffiliationsAndNotice}{{ }Correspondence to:}%
    {\newline\textsuperscript{\textdagger}\,Corresponding author:}{}{}
  \makeatletter
  \patchcmd{\printAffiliationsAndNotice}{\icmlcorrespondingauthor@text.}%
    {\icmlcorrespondingauthor@text.\newline\textsuperscript{\textdaggerdbl}\,Zishang Chen and Chunhao Tian conducted this work during their internships at Tencent.}{}{}
  \makeatother
  \printAffiliationsAndNotice{\raggedright
    \hspace*{\dimexpr\footnotesep-1.8em\relax}\textsuperscript{*}\,Equal contribution}
  \endgroup
\else
  \printAffiliationsAndNotice{\textsuperscript{*}Equal contribution.\enspace}
\fi

\begin{abstract}
Generative recommenders retrieve items by decoding their semantic
identifiers with beam search. Cross-entropy training rewards the
likelihood of the complete identifier. Yet beam search keeps at most
$B$ prefixes alive at each step, so a single weak prefix can eliminate
a target even when its overall likelihood is high.
We introduce \mbox{\textbf{B-Alive}}, a training objective that
promotes survival of the target path throughout decoding. At each depth,
we compare the target prefix with the $B$-th best competitor across
all retained parents. We show that the largest of these cumulative
score gaps along the path determines whether the target survives.
B-Alive turns this \emph{bottleneck gap} into a smooth path loss. A lightweight proxy
estimates the pruning boundary without an extra backbone pass and
doubles as a draft model for faster decoding. We show that the loss
yields a token-weighted cross-entropy gradient and bound the weight
error from proxy scoring on a fixed frontier by
$\mathcal{O}(\sqrt{\epsilon})$, where $\epsilon$ bounds the
accumulated KL divergence.
Across four benchmarks, two backbones, and three beam widths,
B-Alive achieves the best Recall in all 24 settings, by up to
18.2\%, while decoding 14\%--32\% faster. In a 7-day A/B test on the WeChat MiniApp Platform,
B-Alive increased ad revenue by 2.7\% in the generative retrieval branch.
\end{abstract}

\section{Introduction}
\label{sec:intro}

A generative recommender retrieves an item by generating its
\emph{semantic identifier}, a short sequence of discrete
codes~\citep{rajput2023generative}. This approach extends
earlier work on document retrieval~\citep{tay2022dsi} and entity
linking~\citep{decao2021autoregressive}. The model encodes the catalog
in its parameters and a prefix tree. A single beam search over valid
identifiers can then produce a ranked list at a fraction of the cost
of scoring millions of item embeddings~\citep{yu2026apao}. This
efficiency has made generative retrieval attractive for industrial
recommenders~\citep{zhou2025onerec,yang2025cobra}.

The search procedure changes what the model must learn. Under teacher
forcing, the model always sees the correct prefix. Cross-entropy
rewards the likelihood of the complete identifier, so strong later
predictions can compensate for a weak early one. Beam search keeps
at most $B$ prefixes alive at each step. Once a prefix leaves the
beam, no later prediction can recover the item. In the experiments
of \citet{yang2026bear}, more than 80\% of the positive items ranked
in the top $B$ by overall probability were pruned before decoding
ended. This \emph{training--inference inconsistency} makes prefix
survival central to retrieval.

Recent work addresses this gap from three directions. Some objectives
compare the target with its siblings~\citep{yang2026bear}, sampled
negatives~\citep{yu2026apao}, or a corpus-level prefix
prior~\citep{sun2026path}. Others distill cached teacher
beams~\citep{zhang2026smartgr} or query a privileged self-teacher at
states near the pruning boundary~\citep{guo2026saopsd}. A third line
of work changes how candidates are scored during
decoding~\citep{li2026bad,jiang2026vstar,yang2026rgd,shan2026tcbsa}.

Consider a beam of width two. A target prefix can outrank every
sibling and still be pruned if two children of the other parent
have higher cumulative scores. Even a child with a lower conditional
probability can overtake the target if its parent has accumulated
a large enough lead. A change in the other branch alone can thus
reverse the pruning decision while the target's probability and
sibling rank stay fixed.

Survival therefore depends on competition at two scales. \emph{Across the beam}, extensions
of all retained parents compete for the same $B$ slots.
\emph{Along the path}, the target must secure one of those slots at
every depth.

We introduce \mbox{\textbf{B-Alive}}, a training objective designed to
keep the target path alive in a beam of width $B$. At each depth, we
subtract the target prefix's cumulative score from that of the $B$-th
best competitor on the entire frontier. We show that these $T$ gaps
reduce to a single condition. The target survives if and only if
the largest gap along its path, the \emph{bottleneck gap}, is
non-positive (\cref{sec:path-objective}).
Smoothing this condition yields a bounded path loss that we add to
cross-entropy (\cref{sec:surrogate}).

Computing the boundary exactly would require running beam search
with the backbone during training~\citep{wiseman2016sequence,yang2026bear}.
Instead, a lightweight \emph{frontier proxy} learns online from the
backbone and scores competing prefixes during a surrogate search
(\cref{sec:frontier}). Training requires a single backbone pass.
At inference, the same proxy drafts several steps ahead for the
backbone to verify in parallel.

Differentiating the path loss reveals how B-Alive distributes credit
(\cref{sec:weights}). It emphasizes paths near the pruning boundary,
locates their bottlenecks, and rewards the tokens that contribute to
those prefixes. On a fixed surrogate frontier, the error in each
token weight due to proxy scoring is at most
$C\sqrt{\sum_t\epsilon_t}$, where $\epsilon_t$ bounds the KL
divergence from the backbone over prefixes expanded at depth $t$.

Our contributions are summarized as follows.
\begin{itemize}[leftmargin=*,itemsep=1pt,topsep=2pt]
\item We show that a target survives beam search if and only if its
  bottleneck gap to the $B$-th best frontier
  competitor is non-positive, which makes the cumulative, cross-parent, and
  width-dependent pruning boundary explicit.
\item We propose B-Alive, which relaxes the gap into a smooth path
  loss. Its online-aligned frontier proxy keeps training to one
  backbone pass and doubles as a draft model for faster decoding.
  We derive the resulting token weights and bound their sensitivity
  to proxy scoring errors on a fixed frontier in terms of the
  accumulated KL divergence.
\item Across four benchmarks, two backbones, and three beam widths,
  B-Alive leads all 24 Recall comparisons (+3.8\% on TIGER and
  +6.7\% on Llama on average over the best baseline). It decodes
  14\%--32\% faster. GMV(Normal) rose by 1.81\% in
  WeChat's generative retrieval branch.
\end{itemize}

\begin{figure*}[t]
\centering
\includegraphics[width=\textwidth]{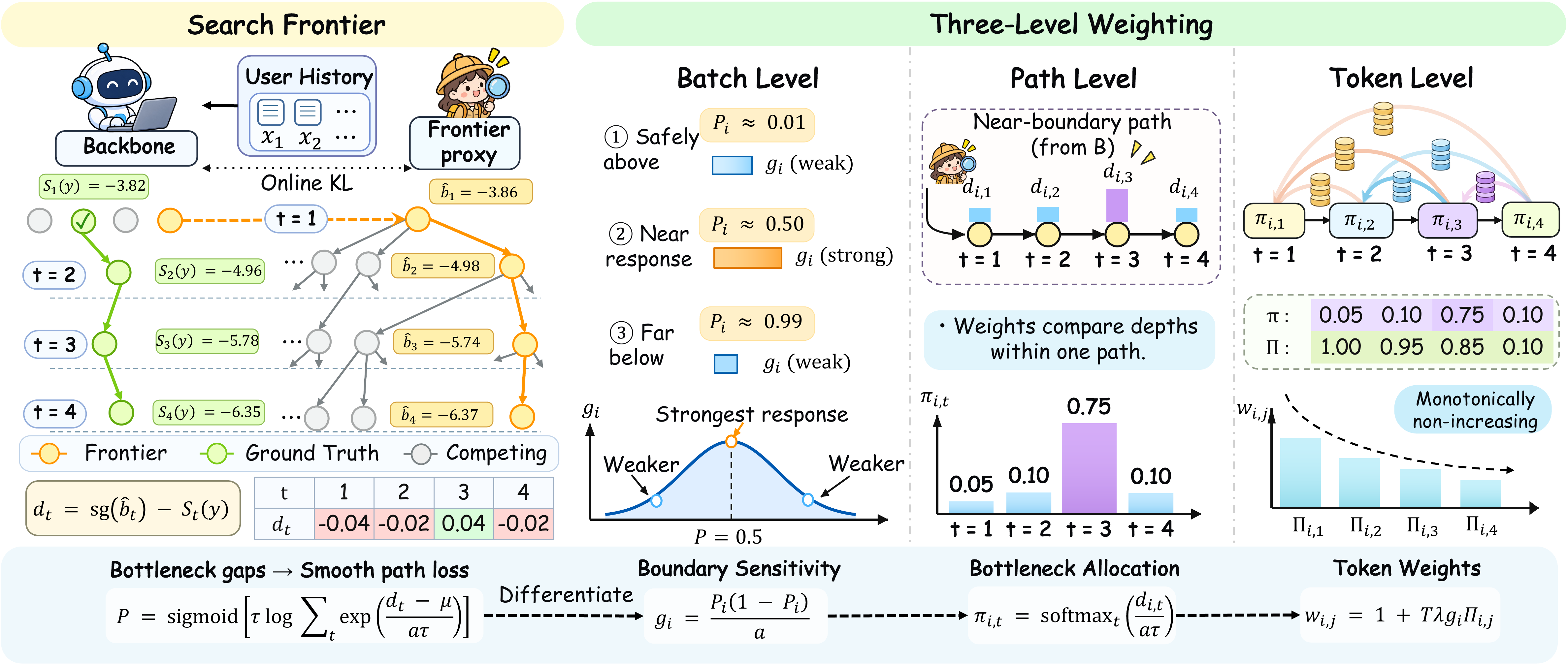}
\caption{Overview of B-Alive. The search frontier (left) is estimated online by
a lightweight proxy, and the resulting bottleneck gaps are relaxed into the
path loss $P$. The gradient of $P$ reveals how B-Alive reweights
cross-entropy at the batch, path, and token levels (right).}
\label{fig:overview}
\end{figure*}

\begin{table}[t]
\caption{What each objective compares the target with. A reference is
\emph{cumulative} if it is a prefix score rather than a single-token
probability, \emph{cross-parent} if it spans all surviving parents, and
\emph{width-aware} if it is set by $B$; \emph{in loss} if it enters the
objective rather than only selecting states. The last three columns indicate
a single backbone pass per example, no teacher, and faster decoding.}
\label{tab:related}
\centering
\scriptsize
\setlength{\tabcolsep}{0pt}
\renewcommand{\arraystretch}{1.08}
\newlength{\compcheckw}
\newlength{\compmethw}
\newlength{\comprefw}
\settowidth{\compmethw}{\textbf{SA-OPSD}}
\addtolength{\compmethw}{0.7em}
\settowidth{\comprefw}{rank-$B$ frontier}
\addtolength{\comprefw}{0.2em}
\setlength{\compcheckw}{\dimexpr(\columnwidth-\compmethw-\comprefw)/7\relax}
\newcommand{\mcol}[1]{\makebox[\compmethw][l]{#1}}
\newcommand{\rcol}[1]{\makebox[\comprefw][l]{#1}}
\newcommand{\chd}[2]{\makebox[\compcheckw][c]{\shortstack{#1\\#2}}}
\newcommand{\chc}[1]{\makebox[\compcheckw][c]{#1}}
\begin{tabular}{@{}ll*{7}{c}@{}}
\toprule
\mcol{\raisebox{0.9ex}{\textbf{Method}}} & \rcol{\raisebox{0.9ex}{\textbf{Reference}}}
 & \chd{Cumu-}{lative} & \chd{Cross-}{parent} & \chd{Width-}{aware} & \chd{In}{loss} & \chd{Single}{pass} & \chd{No}{teacher} & \chd{Faster}{decode} \\
\midrule
\mcol{BEAR} & \rcol{$B$ siblings} & \chc{\no} & \chc{\no} & \chc{\yes} & \chc{\yes} & \chc{\yes} & \chc{\yes} & \chc{\no} \\
\mcol{APAO} & \rcol{negatives} & \chc{\yes} & \chc{\no} & \chc{\no} & \chc{\no} & \chc{\yes$^\dagger$} & \chc{\yes} & \chc{\no} \\
\mcol{PATH} & \rcol{prior} & \chc{\no} & \chc{\no} & \chc{\no} & \chc{\no} & \chc{\no} & \chc{\yes} & \chc{\no} \\
\mcol{SmartGR} & \rcol{teacher beam} & \chc{\yes} & \chc{\yes} & \chc{\yes$^\ddagger$} & \chc{\no} & \chc{\no} & \chc{\no} & \chc{\no} \\
\mcol{SA-OPSD} & \rcol{teacher} & \chc{\yes} & \chc{\yes} & \chc{\yes} & \chc{\no} & \chc{\no} & \chc{\no} & \chc{\no} \\
\midrule
\rowcolor{ours} \mcol{B-Alive} & \rcol{rank-$B$ frontier} & \chc{\yes} & \chc{\yes} & \chc{\yes} & \chc{\yes} & \chc{\yes} & \chc{\yes} & \chc{\yes} \\
\bottomrule
\end{tabular}

\vspace{1pt}
{\scriptsize $^\dagger$Pointwise form; the pairwise form is multi-pass.
$^\ddagger$Teacher beam width.}
\vspace{-14pt}
\end{table}

\section{Related Work}
\label{sec:related}

Generative recommendation replaces
embedding-based retrieval~\citep{hidasi2016session,kang2018self,sun2019bert4rec}
with token-by-token decoding, advanced by semantic-ID
tokenizers~\citep{lee2022autoregressive,rajput2023generative,wang2024letter,zhu2024cost,liu2024lamia},
backbones~\citep{geng2022recommendation,zheng2024adapting}, and item-level
objectives~\citep{chen2024softmax}. The gap between teacher forcing and
beam search has motivated work on exposure bias and search-aware
training~\citep{bengio2015scheduled,ranzato2016sequence,collins2004incremental,daume2005learning,wiseman2016sequence,goyal2018continuous}.\\
\textbf{Stand-ins for the pruning boundary.}
Survival in a beam is not a property of the target alone: it is decided
\emph{relative} to everything still alive in the search, and shifts with
the model and the beam width. A loss, by contrast, prefers a reference
fixed in advance. Recent work reads as a series of stand-ins that
reconcile the two, each buying tractability with part of the boundary's
meaning. BEAR~\citep{yang2026bear} uses the $B$-th best sibling, a margin
that is width-aware but local, blind to how far the path has already
fallen behind; APAO~\citep{yu2026apao} restores cumulative scores through
sampled negatives, at the price of ignoring $B$; PATH~\citep{sun2026path}
anchors the first two codes to corpus statistics, stable precisely because
it ignores the model's state. Distillation instead outsources the
comparison: SmartGR~\citep{zhang2026smartgr} teaches the student to
survive a larger teacher's frontier, and SA-OPSD~\citep{guo2026saopsd}
runs the student's own beam search, yet uses the rank-$B$ boundary only to
decide \emph{where} to supervise a per-token
divergence~\citep{zhao2026opsd}. The boundary is computed and then
discarded---knowing where the search fails is not learning against it.\\
\textbf{Repairing the search instead.}
A third line accepts the likelihood as given and rescores candidates with
a backtracking head~\citep{li2026bad}, a value
function~\citep{jiang2026vstar}, a step-level reward
model~\citep{yang2026rgd}, or a discriminative
recommender~\citep{shan2026tcbsa}, leaving scorer and search in standing
disagreement and paying for it with an extra model at every query.\\
\textbf{Our position.}
These lines circle one quantity without making it the objective: the
margin to the $B$-th best competitor on the frontier
(\cref{eq:boundary}). B-Alive puts this boundary into the loss. It, too,
approximates, so the question is not whether but \emph{what}: B-Alive
approximates the true rank-$B$ boundary of its own search, in one backbone
pass without a teacher, with weight error bounded by the proxy's KL; the
same proxy speeds up decoding
(\cref{tab:related}; details in \cref{app:related}).

\section{Preliminaries}
\label{sec:preliminaries}

We first describe the training objective and beam search for
generative recommendation (\cref{sec:gr}). We then contrast
beam search with full-space ranking to expose the training--inference
inconsistency (\cref{sec:retention}), and examine how existing beam-aware
objectives address it (\cref{sec:prior}).

\subsection{Generative Recommendation}
\label{sec:gr}

\textbf{Training.}
In sequential recommendation, a user is described by the interaction
history $x$, and the task is to predict the next item from a corpus
$\mathcal I$. Generative recommendation casts this task as sequence
generation: every item is tokenized into a \emph{semantic identifier}
(SID), a sequence of $T$ discrete codes from a vocabulary $\mathcal V$,
using rule-based or vector-quantization methods such as
RQ-VAE \citep{rajput2023generative}. With $y=(y_1,\ldots,y_T)$ the SID of
the target item and $y_{<t}$, $y_{\le t}$ its prefixes, an autoregressive
model $p_\theta$ predicts each token from the history and the preceding
tokens, defining the \emph{token score} and \emph{prefix score}
\begin{equation}
s_t(y)=\log p_\theta(y_t\mid x,y_{<t}),\qquad
S_t(y)=\sum_{j\le t}s_j(y),
\label{eq:prefix-score}
\end{equation}
so that $S_T(y)=\log p_\theta(y\mid x)$. The model is trained by teacher
forcing: the ground-truth prefix $y_{<t}$ is supplied at every step, and
the cross-entropy loss
\begin{equation}
\Lce(x,y)=\frac1T\sum_{t=1}^{T}\ell_t,\qquad \ell_t=-s_t(y),
\label{eq:ce}
\end{equation}
raises the likelihood of each target token against all tokens in
$\mathcal V$. We compute all $T$ losses in one forward pass.\\
\textbf{Inference.}
At inference, the model must generate its own prefixes. Since
scoring every item in $\mathcal I$ is prohibitive, generative recommenders
decode with beam search over the trie of valid SIDs. With
$\mathcal A(u)\subseteq\mathcal V$ the tokens extending prefix $u$ toward some
item, each step from $\mathcal B_0=\{\varnothing\}$ keeps the $B$ extensions
with the highest cumulative scores:
\begin{equation*}
\begin{aligned}
S(u\oplus v)&=S(u)+\log p_\theta(v\mid x,u),\\
\mathcal C_t&=\bigl\{u\oplus v: u\in\mathcal B_{t-1},\ v\in\mathcal A(u)\bigr\},\\
\mathcal B_t&=\operatorname*{Top\text{-}\mathit{B}}_{u\in\mathcal C_t}S(u).
\end{aligned}
\end{equation*}
The final list ranks the $B$ SIDs in $\mathcal B_T$ by score.

\subsection{Training--Inference Inconsistency}
\label{sec:retention}

Training and inference judge the same target by different criteria.
Cross-entropy rewards the total score $S_T(y)$: were every item scored, the
target would be recalled whenever $\operatorname{rank}_{\mathcal I}S_T(y)\le B$,
and a weak early prefix could be redeemed by strong later tokens. Beam
search grants no such redemption. Pruning a prefix removes all its descendants,
so the target is recalled if and only if it survives every step,
\begin{equation}
R(x,y)=\prod_{t=1}^{T}\Ind\bigl[y_{\le t}\in\mathcal B_t\bigr].
\label{eq:retention}
\end{equation}
The \emph{retention} indicator $R$ turns one ranking into a conjunction of
$T$, each against competitors shaped by all earlier pruning, which teacher
forcing never sees. A candidate is pruned exactly when $B$ others outscore
it; with
\begin{equation}
b_t=\operatorname*{max^{(\mathit B)}}_{u\in\mathcal C_t\setminus\{y_{\le t}\}}S(u),
\qquad
\delta_t=b_t-S_t(y),
\label{eq:boundary}
\end{equation}
where $\max^{(B)}$ denotes the $B$-th largest value ($-\infty$ if fewer
than $B$ competitors exist), a retained parent yields a retained child if
and only if $\delta_t<0$. Teacher forcing evaluates $S_t(y)$ at every
depth, so the \emph{boundary gap} remains defined even after pruning.
It is measured on the \emph{cumulative} scale $S_t$, against the
\emph{whole frontier} $\mathcal C_t$ rather than a single parent, and at
the $B$-th \emph{order statistic}, so it depends on the beam width.

\subsection{Beam-Aware Objectives}
\label{sec:prior}

Computing $\delta_t$ requires beam search to build $\mathcal C_t$.
Existing objectives use cheaper substitutes for $b_t$, each sacrificing
one of its features (\cref{tab:related}).
BEAR~\citep{yang2026bear} uses the local cutoff
$S_{t-1}(y)+\log\beta_t^{B}$, where $\beta_t^{B}$ is the $B$-th largest
next-token probability over $\mathcal A(y_{<t})$, including $y_t$.
When $y_{<t}$ survives, its children form a subset of $\mathcal C_t$,
so the target's local rank cannot exceed its global rank.
A local top-$B$ rank is therefore necessary but insufficient for retention.
The shared parent score cancels in the local gap,
\begin{equation}
\delta^{\mathrm{sib}}_t=\log\beta_t^{B}-s_t(y),
\label{eq:bear-gap}
\end{equation}
leaving a local margin blind to how far the path has fallen behind.
APAO \citep{yu2026apao} supervises the prefix scores $S_t(y)$ on the
cumulative scale, against sampled negatives or with no reference.
Its objective is independent of $B$, unlike the $B$-th largest
frontier score in \cref{eq:boundary}.

\section{Method}
\label{sec:method}

We train the model to retain the target during beam search. We first
reduce the pruning risk to a single quantity, the bottleneck gap of the
target path (\cref{sec:path-objective}), relax it into a differentiable
loss (\cref{sec:surrogate}), and estimate the boundary it requires at low
cost (\cref{sec:frontier}). Differentiating the loss reveals B-Alive as
cross-entropy with path-aware token weights (\cref{sec:weights});
\cref{fig:overview} summarizes the pipeline.

\subsection{Pruning Risk as a Bottleneck Gap}
\label{sec:path-objective}

For a fixed beam width $B$, we seek to minimize the probability of losing
the target during search,
\begin{equation}
\min_\theta\ \mathbb E_{(x,y)\sim\mathcal D}\bigl[1-R(x,y)\bigr].
\label{eq:pruning-risk}
\end{equation}
Applying \cref{eq:boundary}
depth by depth turns the conjunction in \cref{eq:retention} into a single
scalar condition.

\begin{proposition}[Bottleneck characterization]
\label{prop:max-gap}
Without ties,
\begin{equation}
1-R(x,y)=\Ind\Bigl[\max_{1\le t\le T}\delta_t>0\Bigr].
\label{eq:max-gap-risk}
\end{equation}
\end{proposition}

A surviving target clears the boundary at every depth, whereas a lost
target is pruned at a first depth whose parent was still retained, so its
gap is positive there (\cref{app:proof-maxgap}). The path breaks at its
weakest link. Its risk is carried by the
\emph{bottleneck gap} $\max_t\delta_t$, which inherits all three features
of $\delta_t$; optimizing it targets retention itself rather than a
condition that retention merely implies.

\subsection{A Smooth Path Loss}
\label{sec:surrogate}

Gradient descent cannot directly minimize \cref{eq:pruning-risk}.
In \cref{eq:max-gap-risk}, the indicator has zero gradient almost
everywhere, and the maximum selects only the worst depth. We hold the boundary
fixed and smooth both operations.\\
\textbf{Gap.}
The boundary $b_t$ depends on $\theta$ only through the competitors'
scores. We treat it as a fixed reference that the target must clear and
write the gap as
\begin{equation}
d_t=\sg(b_t)-S_t(y)=\sg(b_t)+\sum_{j=1}^{t}\ell_j,
\qquad t\in\mathcal T,
\label{eq:gap}
\end{equation}
where $\sg$ denotes stop-gradient and $\mathcal T=\{t:b_t>-\infty\}$
collects the depths with at least $B$ competitors. The gap can fall only by reducing
the target token losses in \cref{eq:ce}.\\
\textbf{Maximum and indicator.}
With a center $\mu$ and a scale $a>0$, let $z_t=(d_t-\mu)/a$. We replace the
maximum by a smooth maximum of temperature $\tau>0$ and the indicator by the
logistic function $\sigma$, giving the path loss
\begin{equation}
P(x,y)=\sigma(Z),\qquad Z=\tau\log\sum_{t\in\mathcal T}\exp(z_t/\tau).
\label{eq:proxy}
\end{equation}
Here $\tau$ controls how sharply $P$ concentrates on the bottleneck and $a$
how sharply it responds around the threshold; for $\mu=0$ and $a\to0$,
$P$ recovers \cref{eq:max-gap-risk}.\\
\textbf{Objective.}
Minimizing $P$ alone would only push targets above the boundary, without
fitting the observed item itself. B-Alive therefore adds it to the
likelihood objective of \cref{eq:ce}, giving the per-example loss
\begin{equation}
\mathcal L_{\textnormal{B-Alive}}(x,y)=\Lce(x,y)+\lambda\,P(x,y),
\label{eq:objective}
\end{equation}
where $\lambda\ge0$ and $P=0$ when
$\mathcal T=\varnothing$.

\subsection{Estimating the Competition Boundary}
\label{sec:frontier}

Computing $b_t$ requires scoring the model's own frontier, whereas a single
teacher-forced pass evaluates $p_\theta$ only along the target path
$y_{<t}$. Building the frontier exactly would require $\mathcal O(BT)$
backbone passes per example, i.e., full decoding at every training
step~\citep{yang2026bear}. We instead approximate $b_t$ while keeping a
single backbone pass.\\
\textbf{Frontier proxy.}
We keep the beam search but change who scores off-target prefixes. A
lightweight \emph{frontier proxy} $q_\phi(v\mid h_x,u)$ reads the
backbone's history representation $h_x$ and predicts next tokens after any
prefix $u$, while target prefixes $y_{<t}$ (including the shared root
$y_{<1}=\varnothing$) reuse $p_\theta(\cdot\mid x,y_{<t})$ from the
teacher-forced pass:
\begin{equation}
\hat p(v\mid x,u)=
\begin{cases}
p_\theta(v\mid x,u), & u=y_{<t},\ 1\le t\le T,\\
q_\phi(v\mid h_x,u), & \text{otherwise}.
\end{cases}
\label{eq:scorer}
\end{equation}
Running beam search (\cref{sec:gr}) with $\hat p$ yields scores $\hat S$,
candidates $\hat{\mathcal C}_t$, and beams $\hat{\mathcal B}_t$, giving the
surrogate boundary
\begin{equation}
\hat b_t=\operatorname*{max^{(\mathit B)}}_{u\in\hat{\mathcal C}_t\setminus\{y_{\le t}\}}\hat S(u),
\label{eq:boundary-hat}
\end{equation}
which replaces $b_t$ in \cref{eq:gap}. By construction,
$\hat S(y_{\le t})=S_t(y)$, so the search differs only on off-target
prefixes and $\hat b_t=b_t$ whenever $q_\phi=p_\theta$.\\
\textbf{Online alignment.}
Because $p_\theta$ evolves during training, $q_\phi$ is aligned online
under the same single-pass budget using the backbone's target-path
distributions $p_t=p_\theta(\cdot\mid x,y_{<t})$. With
$q_t=q_\phi(\cdot\mid h_x,y_{<t})$, it minimizes
\begin{equation}
\mathcal L_{\mathrm{proxy}}(\phi)=
\frac{1}{T-1}\sum_{t=2}^{T}
\operatorname{KL}\bigl(p_t\,\big\|\,q_t\bigr),
\label{eq:proxy-align}
\end{equation}
skipping the root $t=1$, which the proxy never scores. The proxy uses a
separate optimizer with no gradient flow between the two networks. After an
initial warm-up without the path loss (\cref{app:warmup}), both networks
update jointly online with $\hat b_t$ recomputed at every step.\\
\textbf{Inference acceleration.}
In speculative beam decoding~\citep{lin2025atspeed}, $q_\phi$ drafts
several levels for the backbone to verify in parallel. Pruning and
ranking use only backbone scores, reproducing standard beam search
in exact arithmetic. Floating-point rounding can reorder nearly tied
prefixes (\cref{app:speculative}).

\begin{table*}[t]
\caption{Overall Recall (\%) across four datasets and two backbones. R@$B$ uses beam width $B$. We report means over three seeds with standard deviations in subscripts. For each backbone, \textbf{bold} marks the best result and gray marks the best baselines at the displayed precision. \emph{Improv.} is B-Alive's relative gain over the strongest baseline, computed from unrounded means. See \cref{tab:overall-ndcg} (\cref{app:ndcg}) for NDCG.}
\label{tab:overall}
\centering
\scriptsize
\setlength{\tabcolsep}{2.0pt}
\renewcommand{\arraystretch}{0.96}
\resizebox{\textwidth}{!}{%
\begin{tabular}{@{}c@{\hspace{3pt}}l *{3}{c}!{\hspace{2pt}{\color{black!28}\vrule width 0.35pt\relax}\hspace{2pt}}*{3}{c}!{\hspace{2pt}{\color{black!28}\vrule width 0.35pt\relax}\hspace{2pt}}*{3}{c}!{\hspace{2pt}{\color{black!28}\vrule width 0.35pt\relax}\hspace{2pt}}*{3}{c}@{}}
\toprule
& \multirow{2}{*}{\textbf{Method}}
& \multicolumn{3}{c!{\hspace{2pt}{\color{black!28}\vrule width 0.35pt\relax}\hspace{2pt}}}{\bbname{Office}}
& \multicolumn{3}{c!{\hspace{2pt}{\color{black!28}\vrule width 0.35pt\relax}\hspace{2pt}}}{\bbname{Grocery}}
& \multicolumn{3}{c!{\hspace{2pt}{\color{black!28}\vrule width 0.35pt\relax}\hspace{2pt}}}{\bbname{Beauty}}
& \multicolumn{3}{c}{\bbname{Yelp}} \\
\cmidrule(lr){3-5}\cmidrule(lr){6-8}\cmidrule(lr){9-11}\cmidrule(lr){12-14}
& & \kk{R@10} & \kk{R@20} & \kk{R@40} & \kk{R@10} & \kk{R@20} & \kk{R@40} & \kk{R@10} & \kk{R@20} & \kk{R@40} & \kk{R@10} & \kk{R@20} & \kk{R@40} \\
\midrule
\multirow{8}{*}{\rotatebox{90}{\bbname{TIGER}}}
& CE
& 5.86\std{0.45} & 10.06\std{0.50} & 16.83\std{0.76} & 7.47\std{0.06} & 11.72\std{0.23} & 17.20\std{0.28} & 5.92\std{0.08} & 9.18\std{0.14} & 13.40\std{0.09} & 3.64\std{0.13} & 6.09\std{0.08} & 9.95\std{0.11} \\
& IGD
& 5.80\std{0.13} & 9.96\std{0.11} & 16.45\std{0.23} & \cellcolor{bestbl}7.61\std{0.14} & 11.90\std{0.13} & 17.31\std{0.17} & 5.94\std{0.21} & 9.16\std{0.16} & 13.49\std{0.18} & 3.60\std{0.07} & 5.97\std{0.09} & 9.91\std{0.12} \\
& MSL
& \cellcolor{bestbl}6.37\std{0.29} & \cellcolor{bestbl}10.62\std{0.36} & \cellcolor{bestbl}17.13\std{0.46} & 7.59\std{0.16} & 11.61\std{0.11} & 16.89\std{0.25} & \cellcolor{bestbl}6.06\std{0.03} & 9.24\std{0.02} & 13.33\std{0.19} & \cellcolor{bestbl}3.67\std{0.04} & 6.10\std{0.13} & 9.86\std{0.09} \\
& S-DPO
& 6.14\std{0.17} & 10.37\std{0.21} & 16.91\std{0.38} & 7.22\std{0.02} & 11.46\std{0.06} & 16.89\std{0.24} & 5.65\std{0.14} & 9.07\std{0.19} & 13.53\std{0.12} & 3.26\std{0.11} & 5.58\std{0.09} & 9.12\std{0.09} \\
& BEAR
& 6.01\std{0.10} & 9.85\std{0.55} & 16.88\std{0.19} & 7.42\std{0.07} & \cellcolor{bestbl}11.98\std{0.24} & \cellcolor{bestbl}17.35\std{0.15} & \cellcolor{bestbl}6.06\std{0.12} & 9.27\std{0.11} & \cellcolor{bestbl}13.54\std{0.20} & \cellcolor{bestbl}3.67\std{0.10} & \cellcolor{bestbl}6.13\std{0.14} & \cellcolor{bestbl}10.08\std{0.05} \\
& APAO\textsuperscript{pt}
& 6.20\std{0.06} & 10.38\std{0.22} & 17.11\std{0.38} & 7.44\std{0.05} & 11.64\std{0.15} & 17.22\std{0.17} & 5.99\std{0.07} & \cellcolor{bestbl}9.29\std{0.16} & 13.49\std{0.09} & 3.45\std{0.08} & 5.82\std{0.07} & 9.79\std{0.14} \\
\cmidrule(l{2pt}r){2-14}
& \cellcolor{ours}\textbf{B-Alive}
& \cellcolor{ours}\textbf{6.80}\std{0.23} & \cellcolor{ours}\textbf{11.19}\std{0.41} & \cellcolor{ours}\textbf{17.90}\std{0.62} & \cellcolor{ours}\textbf{7.88}\std{0.17} & \cellcolor{ours}\textbf{12.05}\std{0.32} & \cellcolor{ours}\textbf{17.53}\std{0.19} & \cellcolor{ours}\textbf{6.41}\std{0.19} & \cellcolor{ours}\textbf{9.65}\std{0.07} & \cellcolor{ours}\textbf{13.89}\std{0.05} & \cellcolor{ours}\textbf{3.91}\std{0.11} & \cellcolor{ours}\textbf{6.32}\std{0.04} & \cellcolor{ours}\textbf{10.31}\std{0.09} \\
& \cellcolor{ours}\impl{Improv.}
& \cellcolor{ours}\impv{+6.61\%} & \cellcolor{ours}\impv{+5.37\%} & \cellcolor{ours}\impv{+4.48\%} & \cellcolor{ours}\impv{+3.52\%} & \cellcolor{ours}\impv{+0.63\%} & \cellcolor{ours}\impv{+1.03\%} & \cellcolor{ours}\impv{+5.88\%} & \cellcolor{ours}\impv{+3.95\%} & \cellcolor{ours}\impv{+2.58\%} & \cellcolor{ours}\impv{+6.47\%} & \cellcolor{ours}\impv{+3.18\%} & \cellcolor{ours}\impv{+2.25\%} \\
\midrule
\multirow{8}{*}{\rotatebox{90}{\bbname{Llama}}}
& CE
& 4.36\std{0.05} & 7.69\std{0.33} & 13.16\std{0.58} & 6.22\std{0.09} & 9.64\std{0.17} & 13.98\std{0.23} & 4.95\std{0.13} & 7.74\std{0.15} & 11.42\std{0.23} & 2.19\std{0.04} & 3.78\std{0.16} & 6.54\std{0.16} \\
& IGD
& 4.74\std{0.19} & 7.94\std{0.25} & 12.87\std{0.34} & \cellcolor{bestbl}6.63\std{0.16} & 10.06\std{0.12} & 14.54\std{0.17} & 5.04\std{0.09} & 7.84\std{0.13} & 11.49\std{0.22} & 2.19\std{0.03} & 3.78\std{0.01} & 6.47\std{0.07} \\
& MSL
& 4.80\std{0.34} & 7.88\std{0.17} & 13.24\std{0.01} & 6.34\std{0.13} & 9.71\std{0.24} & 14.26\std{0.31} & 4.84\std{0.26} & 7.56\std{0.21} & 11.39\std{0.19} & 2.22\std{0.06} & 3.88\std{0.08} & 6.42\std{0.12} \\
& S-DPO
& 4.63\std{0.18} & 8.33\std{0.29} & 13.65\std{0.13} & \cellcolor{bestbl}6.63\std{0.02} & 10.11\std{0.25} & 14.42\std{0.09} & \cellcolor{bestbl}5.26\std{0.06} & \cellcolor{bestbl}8.05\std{0.13} & \cellcolor{bestbl}11.85\std{0.10} & \cellcolor{bestbl}2.41\std{0.05} & \cellcolor{bestbl}4.06\std{0.18} & \cellcolor{bestbl}6.90\std{0.15} \\
& BEAR
& 4.27\std{0.10} & 7.34\std{0.38} & 12.75\std{0.07} & 6.45\std{0.06} & 9.65\std{0.32} & 13.80\std{0.41} & 4.98\std{0.12} & 7.80\std{0.11} & 11.32\std{0.15} & 2.16\std{0.05} & 3.92\std{0.10} & 6.57\std{0.14} \\
& APAO\textsuperscript{pt}
& \cellcolor{bestbl}4.87\std{0.20} & \cellcolor{bestbl}8.68\std{0.12} & \cellcolor{bestbl}14.34\std{0.26} & 6.58\std{0.20} & \cellcolor{bestbl}10.20\std{0.39} & \cellcolor{bestbl}14.97\std{0.29} & 5.19\std{0.02} & 7.90\std{0.13} & 11.52\std{0.15} & 2.24\std{0.06} & 3.84\std{0.16} & 6.56\std{0.16} \\
\cmidrule(l{2pt}r){2-14}
& \cellcolor{ours}\textbf{B-Alive}
& \cellcolor{ours}\textbf{5.75}\std{0.08} & \cellcolor{ours}\textbf{9.61}\std{0.30} & \cellcolor{ours}\textbf{15.75}\std{0.54} & \cellcolor{ours}\textbf{6.96}\std{0.15} & \cellcolor{ours}\textbf{10.87}\std{0.08} & \cellcolor{ours}\textbf{15.26}\std{0.25} & \cellcolor{ours}\textbf{5.61}\std{0.23} & \cellcolor{ours}\textbf{8.34}\std{0.19} & \cellcolor{ours}\textbf{12.07}\std{0.19} & \cellcolor{ours}\textbf{2.56}\std{0.16} & \cellcolor{ours}\textbf{4.37}\std{0.08} & \cellcolor{ours}\textbf{7.03}\std{0.10} \\
& \cellcolor{ours}\impl{Improv.}
& \cellcolor{ours}\impv{+18.16\%} & \cellcolor{ours}\impv{+10.73\%} & \cellcolor{ours}\impv{+9.86\%} & \cellcolor{ours}\impv{+4.96\%} & \cellcolor{ours}\impv{+6.61\%} & \cellcolor{ours}\impv{+1.91\%} & \cellcolor{ours}\impv{+6.63\%} & \cellcolor{ours}\impv{+3.50\%} & \cellcolor{ours}\impv{+1.91\%} & \cellcolor{ours}\impv{+6.41\%} & \cellcolor{ours}\impv{+7.66\%} & \cellcolor{ours}\impv{+1.82\%} \\
\bottomrule
\end{tabular}}
\end{table*}

\subsection{B-Alive as Token-Weighted Cross-Entropy}
\label{sec:weights}

We now examine how the objective updates the model.
Although the path loss is defined on whole paths, its gradient turns out
to be that of cross-entropy with a reweighting of tokens. This view
explains the mechanism of B-Alive, namely which examples, depths and tokens
receive additional training signal, and places prior objectives on a
common footing.

\begin{proposition}[Token-weighted cross-entropy]
\label{prop:weights}
Let $\pi_t$ be the softmax weights in \cref{eq:proxy} and $\Pi_j$
their suffix sums,
\begin{equation}
\pi_t=\frac{\exp(z_t/\tau)}{\sum_{r\in\mathcal T}\exp(z_r/\tau)},
\quad
\Pi_j=\sum_{t\in\mathcal T,\,t\ge j}\pi_t.
\label{eq:pi}
\end{equation}
Then $\nabla_\theta\mathcal L_{\textnormal{B-Alive}}=\nabla_\theta\widetilde{\mathcal L}$,
where
\begin{equation}
\widetilde{\mathcal L}=\frac1T\sum_{j=1}^{T}\sg(w_j)\,\ell_j,
\,\,\,
w_j=1+T\lambda\,\frac{P(1-P)}{a}\,\Pi_j.
\label{eq:weights}
\end{equation}
\end{proposition}

The proof, a chain rule through the partial sums in \cref{eq:gap}, is
given in \cref{app:proof-weights}.

B-Alive thus uses the same token losses as cross-entropy and changes only
their weights. The weight factorizes into three terms,
each answering a different question.
\begin{itemize}
\item \emph{Which examples?} The gate $P(1-P)/a=\sigma'(Z)/a$ peaks at
  $Z=0$, where the smoothed bottleneck gap reaches $\mu$, and decays
  for targets safely retained ($Z\ll0$) or far below the frontier
  ($Z\gg0$).
\item \emph{Which depths?} The allocation $\pi_t$ favors the largest gaps and
  approaches the bottleneck indicator as $\tau\to0$.
\item \emph{Which tokens?} The credit $\Pi_j$ collects the allocation of
  every prefix containing token $j$, so pressure at a deep bottleneck also
  reaches the tokens that lead to it.
\end{itemize}
In \cref{fig:overview}, the target prefix falls 0.04 below the
boundary at depth three. This depth receives 75\% of the allocation.
Raising the log probability of any of the first three tokens improves
the prefix score. Beam search considers the fourth token only if
this prefix survives. The drop in credit from $\Pi_3=0.85$ to
$\Pi_4=0.10$ therefore equals $\pi_3$.

All three factors are computed per example from the frontier at width $B$.
Prior objectives lack at least one of them: cross-entropy weights all
tokens uniformly; the pointwise form of APAO weights token $j$ by a suffix
sum $\sum_{m\ge j}\omega_m/m$, but with a single simplex vector $\omega$
shared by all examples and independent of $B$ \citep{yu2026apao}; and in
BEAR the signal on $\ell_j$ is determined by step $j$ alone, so a late
bottleneck sends no credit to earlier tokens \citep{yang2026bear}.\\
\textbf{Fidelity of the weights.}
The proxy influences training only through the weights, which depend on
the boundary vector $\boldsymbol b=(b_t)_{t\in\mathcal T}$ through
\cref{eq:gap}; we write $w_j(\boldsymbol b)$ accordingly. To isolate the
error of the proxy's scores, let $\bar b_t$ be the boundary of
\cref{eq:boundary-hat} with $\hat S$ replaced by the backbone's score $S$
on the same surrogate frontier.

\begin{proposition}[Weight fidelity]
\label{prop:fidelity}
Suppose that, for $t=1,\ldots,T$, the scorer is close to the backbone on
every prefix expanded by the surrogate search,
\begin{equation}
\operatorname{KL}\bigl(p_\theta(\cdot\mid x,u)\,\big\|\,\hat p(\cdot\mid x,u)\bigr)\le\epsilon_t,
\quad u\in\hat{\mathcal B}_{t-1}.
\label{eq:kl-assumption}
\end{equation}
Then there is a constant $C$, determined by $(T,\lambda,a,\tau,\mu)$ and
the backbone's scores at $x$, such that
\begin{equation}
\max_{1\le j\le T}\bigl|w_j(\hat{\boldsymbol b})-w_j(\bar{\boldsymbol b})\bigr|
\le C\sqrt{\textstyle\sum_{t=1}^{T}\epsilon_t}.
\label{eq:fidelity}
\end{equation}
\end{proposition}

The weight error is thus controlled by the KL accumulated over the prefixes
that the surrogate search expands. Target prefixes contribute nothing,
since $\hat p=p_\theta$ there, and in particular $\epsilon_1=0$; the
remaining terms measure how well the proxy, aligned on the target path by
\cref{eq:proxy-align}, extends to off-target prefixes. See
\cref{app:fidelity} for the proof.

\section{Experiments}
\label{sec:exp}

We test five predictions of our analysis:
(\textbf{Q1})~does B-Alive improve retrieval across backbones, datasets and
widths, and most under narrow beams (\cref{sec:main-results})?
(\textbf{Q2})~does disabling any factor of \cref{prop:weights} hurt
(\cref{sec:ablation})?
(\textbf{Q3})~does B-Alive reduce the fraction of exact top-$B$ targets
lost to beam pruning (\cref{sec:pruning})?
(\textbf{Q4})~does a model perform best at the width
it was trained for (\cref{sec:width-matching})?
(\textbf{Q5})~does a more faithful proxy give a more accurate boundary
and better recall, and at what cost (\cref{sec:proxy-efficiency})? We also run an
online A/B test on WeChat (\cref{sec:online}).

\subsection{Experimental Setup}
\label{sec:exp-setup}

\textbf{Datasets.}
We evaluate on Yelp and three Amazon Reviews datasets (Office, Grocery, and Beauty).
Following prior work~\citep{wang2024letter,zheng2024adapting}, we apply
5-core filtering and split each user's interactions chronologically:
the last for testing, the penultimate for validation, and the rest
for training. We keep the most recent interactions when truncating
long histories. Dataset statistics are in \cref{tab:datasets}.\\
\textbf{Baselines.}
\textit{Standard likelihood.}
CE maximizes target SID likelihood under teacher forcing
(\cref{eq:ce})~\citep{radford2018improving}.
\textit{Pruning-agnostic objectives.}
IGD~\citep{lin2025igd} reweights token losses by information gain,
MSL~\citep{wang2025msl} restricts the softmax to legal
continuations, and S-DPO~\citep{chen2024softmax} optimizes item-level
preferences against sampled negatives.
\textit{Pruning-motivated objectives.}
BEAR~\citep{yang2026bear} reweights target tokens using the top-$B$
cutoff among legal siblings, and APAO~\citep{yu2026apao} adaptively
weights losses across prefix lengths. We use pointwise APAO in the main
results and add pairwise APAO for cost comparisons
(\cref{app:baselines}).\\
\textbf{Item tokenization and backbones.}
We use pretrained Llama-3.1-8B-Instruct~\citep{grattafiori2024llama3}
to embed items offline. RQ-KMeans~\citep{zhou2025onerec} encodes each
item as a sequence of codebook indices by quantizing the residual at
each successive level. For each dataset, we build the item-to-SID
mapping and the trie of valid SIDs once and share both across all
methods and backbones. We evaluate the T5-based TIGER
encoder--decoder~\citep{raffel2020t5,rajput2023generative} and a
Llama-style decoder-only model. We initialize both backbones from
scratch for base training.\\
\textbf{Implementation details.}
We fix each backbone's architecture across objectives and use
AdamW~\citep{loshchilov2019adamw}. We report Recall@$B$ and
NDCG@$B$~\citep{jarvelin2002cumulated} on the final constrained beam
for $B\in\{10,20,40\}$, averaged over three seeds (\cref{app:data}).

\begin{figure*}[t]
  \centering
  \includegraphics[width=\textwidth]{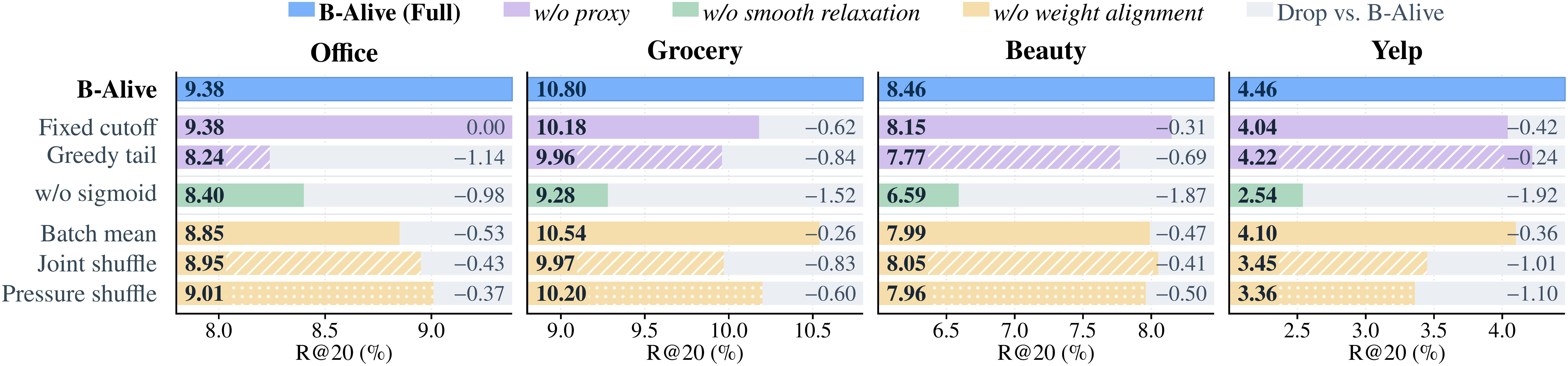}
  \caption{Llama ablations ($B=20$, seed 42). Each panel shows R@20 (\%) on a dataset-specific scale.
  Gray segments show the drop from full B-Alive, with signed changes in percentage points on the right.}
  \label{fig:ablation}
\end{figure*}

\subsection{Overall Performance (Q1)}
\label{sec:main-results}

\textbf{Consistent Recall gains.}
B-Alive achieves the highest mean Recall in all 24 settings
(\cref{tab:overall}). Relative to the strongest baseline in each setting,
it improves Recall by an average of \textbf{3.83\%} on TIGER
(0.63\%--6.61\%) and \textbf{6.68\%} on Llama (1.82\%--18.16\%).
Among the baselines, MSL and BEAR often lead on TIGER, while
APAO\textsuperscript{pt} and S-DPO often lead on Llama. The beam-aware
baselines also show gains over CE, with BEAR improving in 10 of 12
TIGER settings and 6 of 12 Llama settings, and
APAO\textsuperscript{pt} improving in 7 and 12, respectively.
B-Alive's consistent gains are in line with how it models pruning:
it estimates the cutoff across all retained parents at the chosen
beam width and gives more weight to tokens that lead to bottleneck
prefixes on paths near that cutoff. Strengthening these prefixes
helps the target survive pruning and reach the final beam.\\
\textbf{Larger gains under tighter beams.}
\Cref{sec:retention} predicts that a narrower beam raises the boundary
$b_t$ and increases the risk of premature pruning, so optimizing
retention should help most at small $B$. Relative Recall gains
are largest at $B=10$ (9.04\% on Llama and 5.62\% on TIGER
on average, up to 18.16\% on Llama/Office) and smallest at $B=40$ (3.88\%
and 2.59\%). Only B-Alive tracks the $B$-th best competitor across all
parents as the beam narrows.\\
\textbf{Backbone contrast and NDCG.}
Gains are larger on Llama than on TIGER (32.0\% over CE on Llama/Office
R@10, against 16.0\% on TIGER), consistent with a larger pruning deficit of
cross-entropy on the decoder-only backbone. B-Alive also achieves the highest
NDCG in 22 of 24 settings (\cref{tab:overall-ndcg}). In the two
exceptions, its higher Recall comes with a small drop in NDCG.
On TIGER/Grocery, B-Alive scores 5.14 at N@20, just below BEAR's 5.15.
On Llama/Yelp, it scores 2.29 at N@40 compared with 2.35 for
S-DPO. Recall rewards every retained target equally, while NDCG
gives more credit to targets near the top of the beam.

\subsection{Ablation Study (Q2)}
\label{sec:ablation}

\begin{figure*}[t]
  \centering
  \captionsetup[subfigure]{skip=2pt, font=footnotesize}
  \begin{subfigure}[t]{0.214\textwidth}
    \centering
    \includegraphics[height=3.62cm]{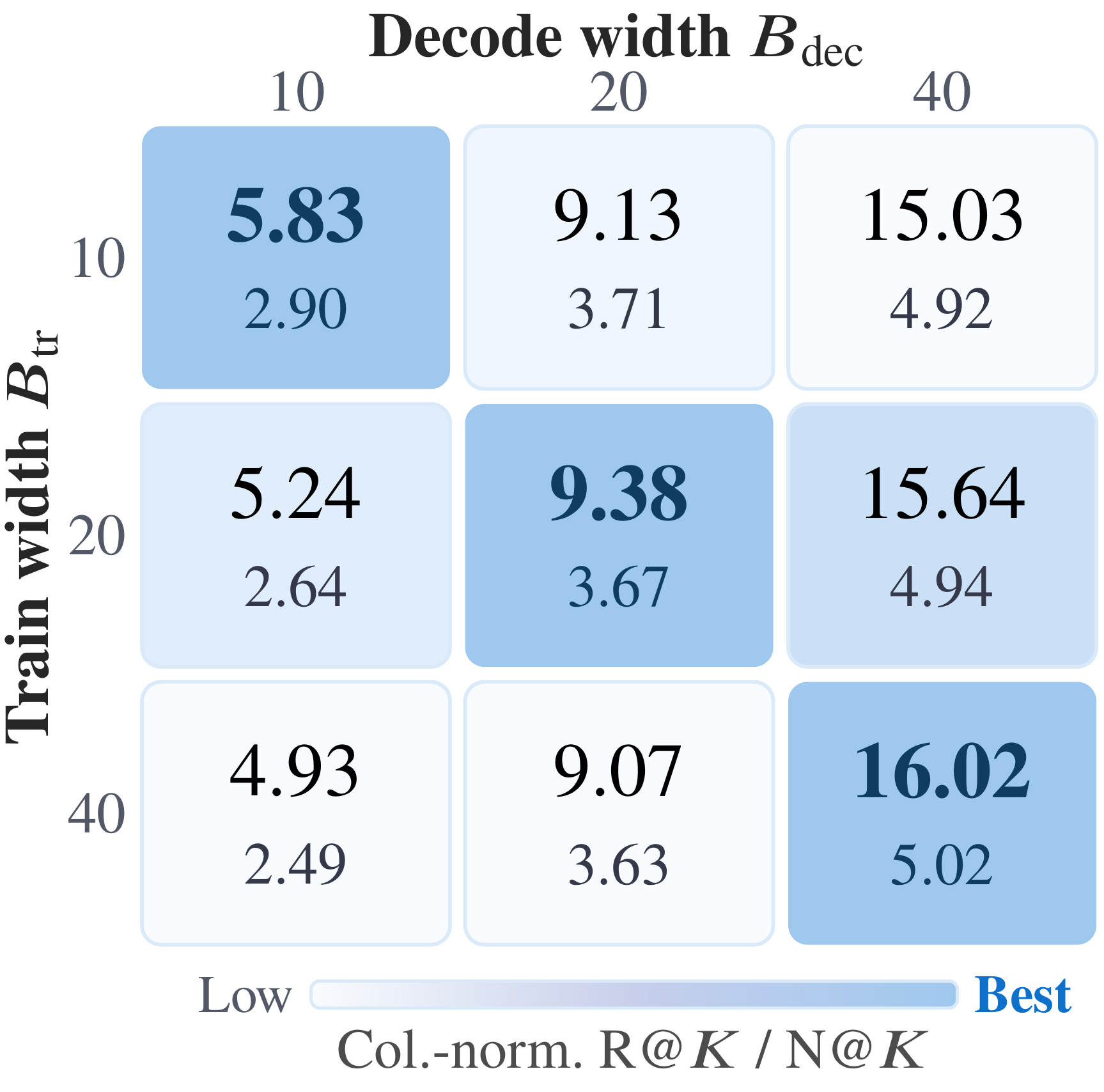}
    \subcaption{Beam-width matching}
    \label{fig:beam-width-matching}
  \end{subfigure}\hfill
  \begin{subfigure}[t]{0.255\textwidth}
    \centering
    \includegraphics[height=3.62cm]{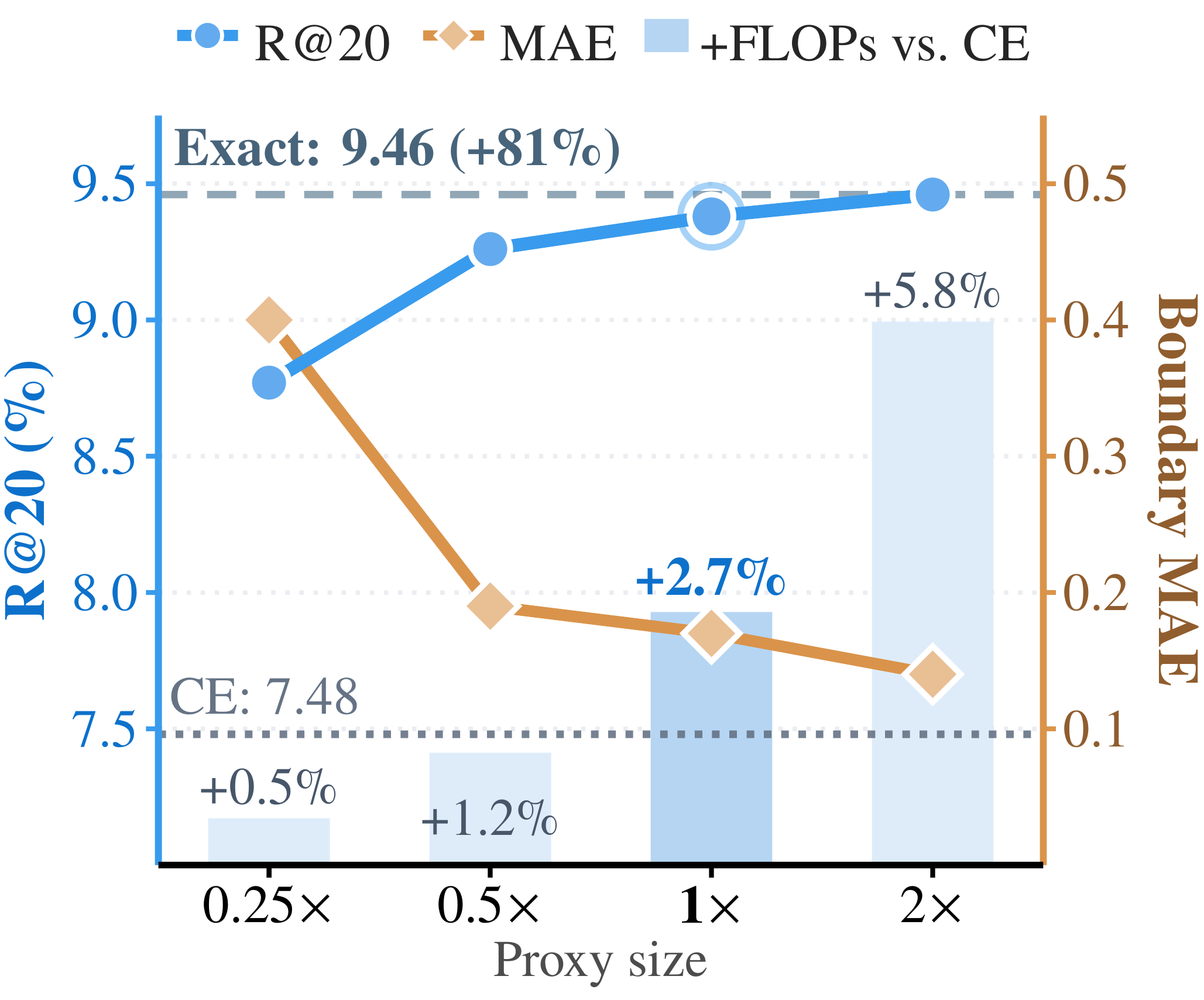}
    \subcaption{Proxy scaling \& cost}
    \label{fig:proxy-scaling}
  \end{subfigure}\hspace{1pt}%
  \begin{subfigure}[t]{0.255\textwidth}
    \centering
    \includegraphics[height=3.62cm]{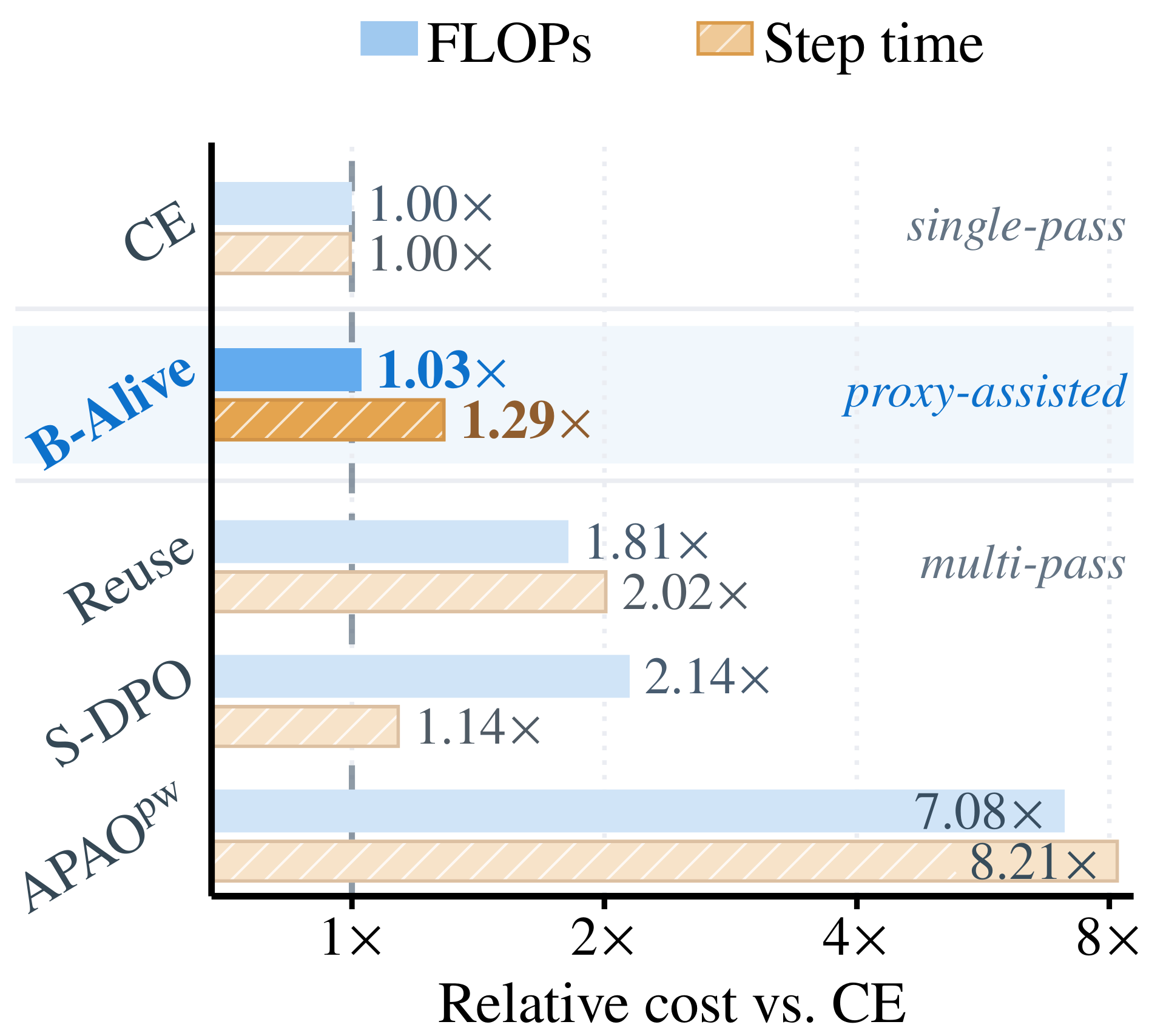}
    \subcaption{Training cost}
    \label{fig:training-cost}
  \end{subfigure}\hfill
  \begin{subfigure}[t]{0.255\textwidth}
    \centering
    \includegraphics[height=3.62cm]{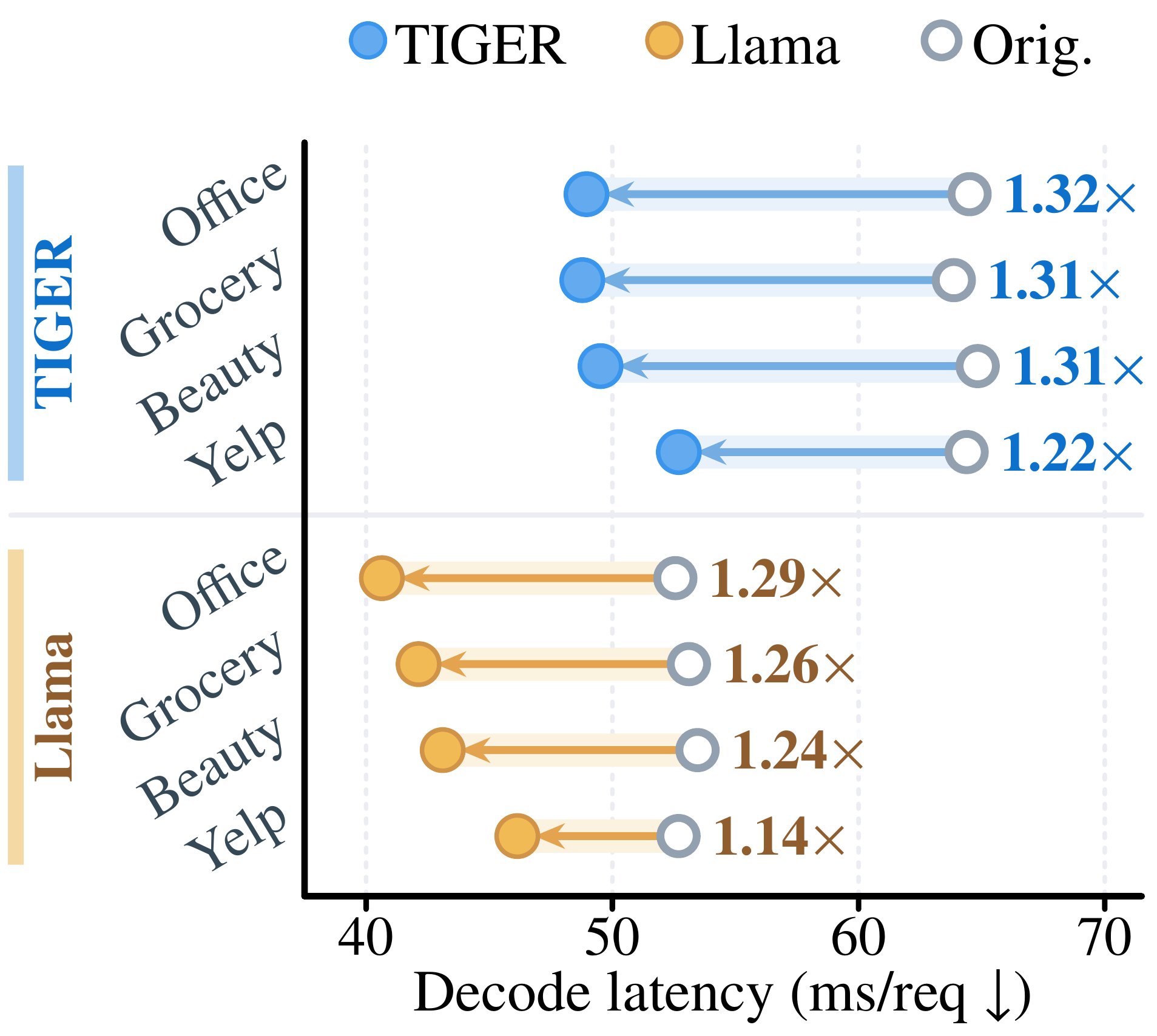}
    \subcaption{Inference speedup}
    \label{fig:speculative-speedup}
  \end{subfigure}
  \vspace{-4pt}
  \caption{Diagnostics and efficiency. Panels (a)--(c) use Llama on Office,
  with $B=20$ in (b) and (c). \textbf{(a)}~R@$B_{\mathrm{dec}}$ (top)
  and N@$B_{\mathrm{dec}}$ (bottom) in \% for
  $B_{\mathrm{tr}},B_{\mathrm{dec}}\in\{10,20,40\}$. Shading is normalized by column.
  \textbf{(b)}~R@20, boundary MAE after the shared first step,
  and extra FLOPs over CE by proxy size and for exact
  \emph{Decoder reuse}. Size denotes relative parameter count.
  \textbf{(c)}~Training FLOPs and step time relative to CE
  (\cref{tab:training-efficiency-full}). \textbf{(d)}~Single-request
  speculative decoding speedup at $B=20$ across all eight
  settings (\cref{tab:speculative}).}
  \label{fig:width-and-scaling}
  \vspace{-4pt}
\end{figure*}

\Cref{fig:ablation} compares six variants covering boundary estimation,
smooth relaxation, and per-example weight alignment (definitions in
\cref{app:ablation}). Every variant falls below full B-Alive on average and none
beats it on any dataset.\\
\textbf{Boundary estimate.}
Replacing the online estimate $\hat b_t$ with a static threshold
(\emph{Fixed cutoff}) lowers R@20 by up to 0.62 points (Grocery).
Expanding deeper prefixes greedily instead of keeping $B$ branches
across parents (\emph{Greedy tail}) costs up to 1.14 points (Office).
Both estimates misplace the gate by failing to track the cross-parent
frontier.\\
\textbf{Smooth relaxation.}
Replacing the sigmoid in \cref{eq:proxy} by an unbounded hinge
(\emph{w/o sigmoid}) yields the largest average drop
(\textminus 0.98 to \textminus 1.92 across datasets). The hinge removes
the bell-shaped gate $P(1-P)/a$ in \cref{prop:weights}. Targets far
below the boundary ($Z\gg0$) receive as much gradient as those near it
($Z\approx0$), diluting the signal.\\
\textbf{Weight alignment.}
\emph{Batch mean} shares one set of depth-wise weights across examples
and lowers Recall on every dataset, supporting the use of example-specific
weights. \emph{Joint shuffle} preserves the weight vectors but assigns
them to different examples. Its drop shows that the gains depend on
matching weights to the right examples, beyond the choice of weight
magnitudes. Shuffling only the sample-level gate (\emph{Pressure shuffle})
also lowers Recall, even though each example retains its own prefix
credit $\Pi_j$. The gate must therefore emphasize the right examples.
\emph{Pressure shuffle} hurts less than \emph{Joint
shuffle} on average across datasets, suggesting that locating each path's
bottleneck depths and crediting the tokens that lead to them also matter.

\subsection{Target Pruning (Q3)}
\label{sec:pruning}

\begin{figure}[t]
    \centering
    \includegraphics[width=\linewidth]{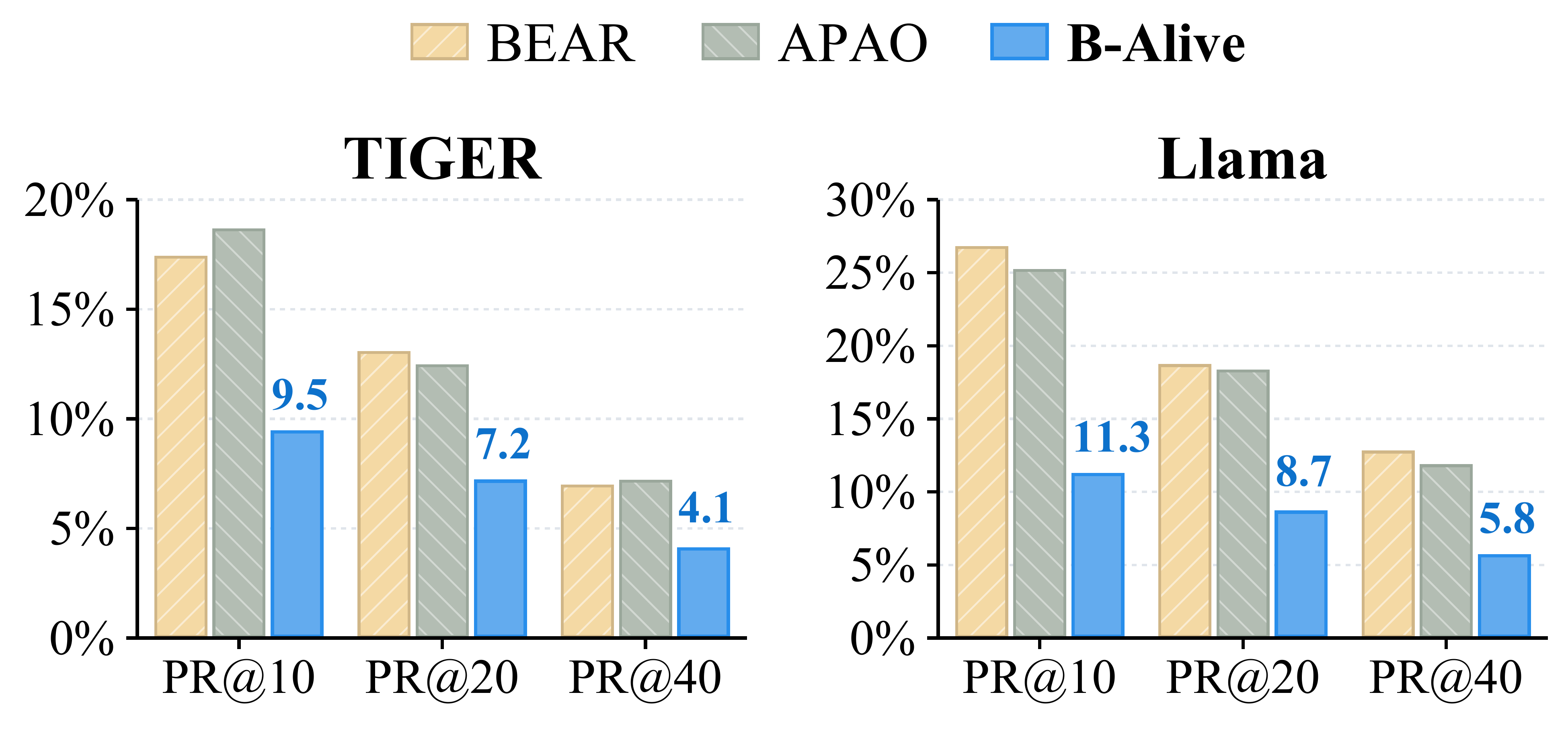}
    \caption{Target pruning rates at each beam width, averaged over
    four datasets for each backbone. Lower is better.}
    \label{fig:pruning}
\end{figure}

To isolate pruning errors from ranking errors, we compute the
pruning rate (PR@$B$), the fraction of targets ranked in the
top $B$ by their exact joint probabilities over the full catalog
but absent from the final beam of width $B$.

As shown in \cref{fig:pruning}, B-Alive consistently achieves the
lowest pruning rate across both backbones and all widths,
reducing it relative to the strongest baseline by
40.9\%--45.6\% on TIGER and 51.6\%--55.2\% on Llama.
The absolute reduction is largest at $B=10$, where tighter
boundaries expose more target prefixes to premature pruning.
These results support our hypothesis that explicitly optimizing
the cross-parent pruning boundary improves target retention,
particularly under limited beam budgets. \Cref{fig:pr-by-dataset} shows the results for individual datasets. This improvement comes without an average loss in full-catalog
ranking quality (\cref{sec:exact-ranking}).

On Yelp with Llama, B-Alive trails BEAR in full-catalog R@20
(4.59\% vs.\ 4.75\%, \cref{tab:exact-recall}) but leads under beam
search with the same checkpoints (4.46\% vs.\ 4.03\%).
The same reversal occurs at beam widths 10 and 40.

\subsection{Beam-Width Matching (Q4)}
\label{sec:width-matching}

Since the boundary in \cref{eq:boundary} is the $B$-th order statistic of
the frontier, B-Alive trained at width $B_{\mathrm{tr}}$ should specialize to
it. \Cref{fig:beam-width-matching} shows all nine combinations of
training and decoding widths.
In Recall, every column peaks on the diagonal (5.83\%, 9.38\% and 16.02\%),
and mismatches are costly: decoding the $B_{\mathrm{tr}}=40$ model at
$B_{\mathrm{dec}}=10$ lowers R@10 by 15.4\% relative (5.83\% to 4.93\%), and
decoding the $B_{\mathrm{tr}}=10$ model at $B_{\mathrm{dec}}=40$ lowers R@40 by
6.2\% (16.02\% to 15.03\%). The diagonal also leads N@$B_{\mathrm{dec}}$ at
$B_{\mathrm{dec}}\in\{10,40\}$; at $B_{\mathrm{dec}}=20$ the narrower model
edges ahead in N@20 (3.71\% against 3.67\%) at a clear cost in R@20 (9.13\%
against 9.38\%). As the boundary predicts, narrow training sharpens
competition among the leading prefixes, whereas wide training spends its
updates on rank-40 paths that a narrow beam prunes anyway; a width-agnostic
objective cannot exhibit this specialization.

\subsection{Proxy Fidelity and Efficiency (Q5)}
\label{sec:proxy-efficiency}

\textbf{Proxy fidelity.}
\Cref{prop:fidelity} bounds the weight error by the proxy's accumulated
KL, which suggests that a more expressive proxy should yield a more accurate
boundary and, through it, better recall. \Cref{fig:proxy-scaling} compares
proxies with roughly 0.25\texttimes{} to 2\texttimes{} the default
parameter count to an oracle that uses the backbone (\emph{Decoder reuse}, $q_\phi=p_\theta$). Boundary MAE decreases
(0.40\,\textrightarrow\,0.19\,\textrightarrow\,0.17\,\textrightarrow\,0.14) and
R@20 rises
(8.77\%\,\textrightarrow\,9.26\%\,\textrightarrow\,9.38\%\,\textrightarrow\,9.46\%).
At 2\texttimes{}, the proxy matches the oracle's R@20.
Larger proxies yield diminishing returns. From 0.25\texttimes{} to
0.5\texttimes{}, R@20 improves by 0.49 percentage points as
the FLOP overhead rises from 0.5\% to 1.2\%. From 1\texttimes{}
to 2\texttimes{}, R@20 improves by only 0.08 points as the
overhead rises from 2.7\% to 5.8\%.\\
\textbf{Training and inference cost.}
Objectives fall into three cost regimes (\cref{fig:training-cost}; full
breakdown in \cref{tab:training-efficiency-full}, \cref{app:cost}).
\emph{Single-pass} methods (CE, IGD, MSL, APAO\textsuperscript{pt}, BEAR) run one
teacher-forced backbone pass without scoring off-target parent prefixes.
\emph{Multi-pass} methods send extra trajectories through the backbone: even
with prefix caching, S-DPO costs 2.1\texttimes{}--4.1\texttimes{} CE FLOPs,
APAO\textsuperscript{pw} 7.1\texttimes{}--22.1\texttimes{} (7.5\texttimes{}--9.0\texttimes{}
step time), and the \emph{Decoder reuse} oracle adds 81.2\% FLOPs
(2.02\texttimes{} step time). B-Alive uses a single backbone pass and
scores off-target prefixes with $q_\phi$ during beam search.
The default proxy recovers 96\% of the oracle's gain over CE (+1.90 against +1.98
R@20) at \textbf{2.7\%} extra FLOPs (1.29\texttimes{} step time on
Office/Llama), and the FLOP overhead stays within \textbf{1.9\%--4.3\%} on
Llama and \textbf{4.1\%--7.6\%} on TIGER across all 24 settings.
With $q_\phi$ as the draft model, speculative beam decoding speeds up
single-request inference by \textbf{22\%--32\%} on TIGER and
\textbf{14\%--29\%} on Llama without further training
(\cref{fig:speculative-speedup,tab:speculative}).

\subsection{Industrial Deployment}
\label{sec:online}

B-Alive has recently been deployed in a real-world industrial
recommendation system on the WeChat MiniApp Platform. In a 7-day
online A/B test covering 5\% of advertising traffic, the generative
retrieval branch recorded statistically significant
gains ($\alpha=0.05$), with +2.7\% in ad revenue,
+5.66\% in click-through rate, and +1.81\% in GMV(Normal).

\section{Conclusion}
\label{sec:conclusion}

We showed that beam-search retention reduces to the cross-parent
bottleneck gap. B-Alive optimizes a smooth path loss with an
online frontier proxy. Its gradient reweights cross-entropy via
a near-boundary gate, bottleneck allocation and prefix credit.
The proxy's accumulated KL bounds the weight error. B-Alive
leads all 24 Recall comparisons with 2\%--8\% extra training
FLOPs and decodes 14\%--32\% faster. B-Alive increased ad revenue by 2.7\% in the WeChat MiniApp Platform's generative retrieval branch.

\section*{Impact Statement}

This paper presents work whose goal is to advance the field of Machine
Learning, specifically training objectives for generative recommendation
under beam search. There are many potential societal consequences of our
work, none of which we feel must be specifically highlighted here.

\section*{AI Disclosure Statement}

Large language models were used solely as assistive tools for language
polishing and grammar checking during manuscript preparation. All research
ideas, theoretical derivations, experimental designs, implementations, and
analyses are the work of the authors, who take full responsibility for the
entire content of this paper.

\bibliography{reference}
\bibliographystyle{icml2026}

\newpage
\appendix
\onecolumn
\makeatletter\let\addcontentsline\paperorigaddcontentsline\makeatother
\setcounter{tocdepth}{2}
\etocdepthtag.toc{mtappendix}
\etocsettagdepth{mtmain}{none}
\etocsettagdepth{mtappendix}{subsection}
\etocsettocstyle{%
  \begin{center}{\Large\bfseries Appendix}\end{center}
  \vspace{0.2em}\noindent\rule{\textwidth}{0.6pt}\par\vspace{0.6em}}%
  {\vspace{0.4em}\noindent\rule{\textwidth}{0.6pt}\par}
\tableofcontents
\clearpage

\raggedbottom
\setlength{\parskip}{3pt plus 1pt minus 2pt}
\setlength{\intextsep}{6pt plus 1pt minus 2pt}
\captionsetup{skip=4pt}

\section{Extended Related Work}
\label{app:related}

Autoregressive recommendation turns item retrieval into a sequence of
prefix decisions. Teacher forcing makes these decisions inexpensive to
supervise, whereas beam search compares prefixes reached from different
parents. The relationship between the training objective and that
competition therefore depends on both the score being optimized and the
set used as a reference. We first review generative recommendation and
search-aware training, then compare B-Alive in detail with beam-aware
objectives, search-aware distillation, and the objectives used in our
experiments.

\paragraph{Sequential and generative recommendation.}
Sequential recommendation models represent a user's recent interactions
and score candidate items according to the inferred next-item preference.
Recurrent and attention-based architectures capture the ordering of
interactions in complementary ways~\citep{hidasi2016session,kang2018self,sun2019bert4rec}.
Generative retrieval changes the output interface: instead of evaluating an
item-scoring function over a catalog, a sequence model generates an item
identifier conditioned on the query or user history. Differentiable search
indexes demonstrate this interface for document retrieval
\citep{tay2022dsi}, while GENRE retrieves entities by generating their
names~\citep{decao2021autoregressive}; TIGER adapts hierarchical semantic identifiers to
recommendation~\citep{rajput2023generative}. P5 casts a wider range of
recommendation tasks as language processing~\citep{geng2022recommendation}.
COBRA combines discrete semantic identifiers with dense representations
in a coarse-to-fine retrieval process~\citep{yang2025cobra}.
These approaches motivate a shared sequence-modeling view, while leaving
open how the probability assigned to identifier tokens relates to the
items actually returned by approximate decoding.

\paragraph{Semantic identifiers.}
The identifier determines both which items share a prefix and which
continuations are valid. Residual quantization progressively refines a
representation through a sequence of codes~\citep{lee2022autoregressive},
which can be used to organize items in a prefix tree
\citep{rajput2023generative}. Subsequent tokenization methods incorporate
collaborative information alongside semantics, as in LC-Rec
\citep{zheng2024adapting}, and study learnable codes with semantic,
collaborative, and diversity objectives, as in LETTER
\citep{wang2024letter}. CoST uses contrastive quantization to encode
item relationships together with semantic information~\citep{zhu2024cost},
while LAMIA represents multiple aspects of an item with parallel semantic
tokens~\citep{liu2024lamia}. End-to-end tokenization further couples the
identifier representation with the recommender's training objective
\citep{liu2024etegrec}. These choices change the structure of the search
tree and can be studied together with B-Alive: once an identifier trie is
fixed, our frontier and its rank-$B$ boundary are defined over the legal
prefixes of that trie.

\paragraph{Exposure bias and search-aware training.}
Teacher forcing supplies the observed previous tokens when predicting the
next one, whereas a model at inference must condition on its own partial
outputs. Scheduled sampling changes the training contexts
\citep{bengio2015scheduled}; sequence-level training uses rewards defined
on generated outputs \citep{ranzato2016sequence}. Search-based structured
prediction instead makes the state of the search procedure part of the
learning problem, including early updates and learning as search
optimization~\citep{collins2004incremental,daume2005learning}.
Beam-search optimization compares the reference path with a competing
beam hypothesis~\citep{wiseman2016sequence}, and continuous beam
relaxations provide another route to differentiating through selection
\citep{goyal2018continuous}. B-Alive builds on the observation that a path
must survive every pruning decision, but estimates the changing
cross-parent frontier with a separate lightweight model. The resulting
loss can be implemented as a weighted teacher-forced likelihood objective,
so the search-dependent signal and the backbone forward pass have distinct
roles.

\paragraph{Preference optimization and token reweighting.}
Training objectives can also encode finer distinctions between candidates:
GR$^2$ incorporates multi-graded relevance into generative retrieval
through constrained contrastive learning~\citep{tang2024graded}.
Preference optimization adds comparisons between preferred and
dispreferred outputs to likelihood-based fine-tuning. DPO formulates such
comparisons using a policy and a reference model
\citep{rafailov2023dpo}; S-DPO extends the comparison to multiple
negatives for recommendation~\citep{chen2024softmax}. At the token level,
IGD and MSL instead change how the likelihood objective treats token
importance and legal continuations~\citep{lin2025igd,wang2025msl}. These
objectives and beam-aware objectives therefore intervene at different
points: preference comparisons distinguish sampled items, while the
rank-$B$ boundary describes competition encountered by the search
procedure.

\paragraph{Speculative decoding.}
Speculative decoding uses a draft model and
verification to reduce sequential generation work
\citep{leviathan2023fast,lin2025atspeed}. Online speculative decoding
adapts draft models to the observed query distribution
\citep{liu2024onlinespeculative}, while Medusa predicts several future
tokens with additional decoding heads~\citep{cai2024medusa}. In these
methods the draft model is trained for decoding alone. Our proxy is trained
to estimate the frontier for the training objective, and the same learned
distribution then serves as a draft at no additional training cost
(\cref{app:speculative}).

\paragraph{Beam-aware training objectives.}
Recent objectives target the mismatch between teacher-forced training and
beam search in three different ways. BEAR~\citep{yang2026bear} acts at
the level of a single parent, penalizing a target token whose probability
falls below the $B$-th best legal sibling. APAO~\citep{yu2026apao}
supervises cumulative prefix scores with adaptive weights over prefix
lengths. PATH~\citep{sun2026path} observes that most retrieval failures
occur in the first two decoding steps, and aligns the joint distribution
of the first two codes with history-conditioned transition statistics
through a forward KL term; at inference it calibrates candidate scores
with pointwise mutual information. None of these objectives evaluates the
target against the $B$-th best competitor on the full frontier: BEAR uses
a single parent, APAO uses sampled negatives or no reference, and PATH
uses a corpus-level transition prior. B-Alive keeps the retention condition
itself as the target and estimates the frontier with a lightweight proxy,
so its reference is cumulative, cross-parent, and width-dependent
(\cref{sec:prior,tab:related}).

\paragraph{Search-aware distillation.}
A related line transfers knowledge from a teacher or a privileged
self-teacher at the states reached by search. SmartGR~\citep{zhang2026smartgr}
distills a larger generative recommender into a smaller one with a
hierarchy-aware SID loss and a beam-aware ranking loss over cached teacher
beams; the student does not run beam search during training, and the
beam loss compares two adjacent cached beams rather than the frontier the
student would build. SA-OPSD~\citep{guo2026saopsd} builds on on-policy
self-distillation~\citep{zhao2026opsd}, where a frozen same-origin teacher
that sees the target title supervises the student's own rollouts through
a per-token divergence. SA-OPSD lets the student run its beam search
during training, spends a limited teacher budget on visited states near
the pruning boundary, and decouples target confidence from sibling
relations in the distillation loss. Both methods change what the model is
taught (a teacher's ranking or distribution), and SA-OPSD uses the
pruning boundary to choose states; B-Alive instead uses the boundary to
define the loss, keeps a single backbone pass by scoring off-target
prefixes with a proxy, and needs no teacher.

\paragraph{Comparison with BEAR.}
At depth $t$, BEAR~\citep{yang2026bear} ranks $y_t$ among the legal
continuations $\mathcal A(y_{<t})$. When this set contains at least $B$
tokens, let $\beta_t^B$ denote its $B$-th largest next-token probability.
The local margin is
\begin{equation}
\delta_t^{\mathrm{sib}}
=\log\beta_t^B-\log p_\theta(y_t\mid x,y_{<t}).
\end{equation}
With distinct scores, $\delta_t^{\mathrm{sib}}\le 0$ means that $y_t$
ranks in the local top $B$. When $y_{<t}$ survives, the target's global
rank equals its local rank plus the number of higher-scoring candidates
from other parents. A single such candidate displaces a target ranked
$B$-th locally.
B-Alive estimates the global cutoff on a surrogate frontier.
The accumulated parent scores remain part of the ranking, and the
resulting path loss allocates pressure to the bottleneck along each example.

\paragraph{Decoding-side interventions.}
Another group leaves training untouched and changes how decoding scores
candidates. BAD~\citep{li2026bad} freezes the backbone, trains a
lightweight backtracking head on its hidden states, and replaces the
next-token probability with a closed-form stationary distribution that
down-weights tokens likely to lead to dead ends; it targets irreversible
early errors and is compatible with beam search. V-STAR~\citep{jiang2026vstar}
couples value-guided decoding, which spends extra search budget on
promising prefixes, with sibling-level policy optimization over the
induced tree. RGD~\citep{yang2026rgd} derives a reward-guided decoding
distribution that combines generation probability with a reward model at
each step without retraining the generator. TCBSA~\citep{shan2026tcbsa}
is training-free: a separately trained discriminative recommender scores
the catalog, its margins over a top-$R$ cutoff are aggregated into
potentials on shared semantic edges, and a confidence gate adds them to
cumulative path scores before each beam selection; the paper also gives a
sufficient condition for target-prefix survival under global beam
competition. These methods either rescore during decoding, change the
sampling distribution for RL, or blend in a second recommender's scores;
B-Alive changes the likelihood objective so that the backbone itself retains
the target, and the proxy it trains for that purpose can additionally act
as a draft model for speculative decoding (\cref{app:speculative}).

\paragraph{Comparison with APAO.}
APAO~\citep{yu2026apao} explicitly optimizes prefixes. With the token
losses $\ell_j$ of \cref{eq:ce}, its pointwise prefix loss is
\begin{equation}
L_t^{\mathrm{pt}}=-\frac{1}{t}S_t(y)
=\frac{1}{t}\sum_{j=1}^{t}\ell_j.
\end{equation}
Its adaptive objective weights prefix losses, with larger weights placed on
harder prefixes. The pairwise form compares the positive prefix against
prefixes of sampled negative items. Both forms operate on cumulative
prefix scores; their adaptive weights do not use the current beam width
or a rank-$B$ frontier boundary. In B-Alive, the signal instead comes from
the gap to the estimated cross-parent boundary. Differentiating the
smooth path risk gives example-specific pressure, an allocation across
depths, and token credit inherited from all affected prefixes
(\cref{sec:weights}). Thus both methods use prefix structure, while their
reference sets and allocation rules express different retrieval criteria.

\section{Method Implementation Details}
\label{app:method}

\subsection{Frontier Proxy Architecture and Search}
\label{app:proxy-arch}
The frontier proxy receives detached representations of the user history
and the partial identifier being scored. Its input combines a history
context vector, embeddings of the visible identifier prefix, and a depth
embedding. A projection produces a prefix query; cross-attention reads the
backbone's history memory, followed by a residual feed-forward block and an
output projection over identifier tokens. In abbreviated notation,
\begin{align}
o_t &= \operatorname{GELU}(W_{\mathrm{in}}
 [h_x; e(y_{<t}); e(t)]),\\
\tilde o_t &= \operatorname{LN}\!\left(o_t+
 \operatorname{Attn}(o_t,H_x,H_x)\right),\\
q_\phi(\cdot\mid h_x,y_{<t})
&=\operatorname{softmax}\!\left(W_{\mathrm{out}}
 \operatorname{LN}(\tilde o_t+\operatorname{MLP}(\tilde o_t))\right).
\end{align}
Here $H_x$ is the detached sequence of history representations and $h_x$
is the corresponding context vector. \Cref{fig:proxy-scaling} examines
how proxy size affects boundary accuracy and cost. History key and value
projections are shared among prefix queries for the same example. Prefix
tokens beyond the current depth are masked, and trie constraints restrict
search to legal continuations.

At a training step, the backbone's teacher-forced pass supplies the
target-prefix distributions and the history representations. The proxy
expands off-target prefixes, while the shared root uses the backbone
distribution. For each depth, the candidate frontier is ranked using
cumulative scores and the rank-$B$ estimate is substituted into the
gap in \cref{eq:gap}. Search and boundary selection are outside the
backbone gradient. The backbone is updated by the weighted objective in
\cref{sec:weights}, while the proxy has a separate optimizer and follows
the teacher-forced distributions through \cref{eq:proxy-align}.

\subsection{Warm-up}
\label{app:warmup}
Because the proxy is inaccurate at initialization, the first epochs train
the backbone with a likelihood warm-up loss only, while the proxy is
already aligned through \cref{eq:proxy-align}. After warm-up, the backbone
objective incorporates the path term, and the proxy continues to track the
backbone distributions.

\subsection{Training Algorithm}
\label{app:algorithm}
Algorithm~\ref{alg:balive-training} collects the operations that produce a
single backbone update. The teacher-forced logits serve two purposes:
they determine the target token losses and provide detached targets for
proxy alignment. The constrained search is performed separately for
each example. Its boundary is treated as a reference when differentiating
the path objective, and the resulting token weights are detached before
the weighted cross-entropy update. The scalar path objective and the
weighted implementation therefore use the same backbone gradient under
the conditions of \cref{prop:weights}. When the frontier has fewer than
$B$ competitors at every depth, the additional pressure is zero and the
update reduces to the warm-up or base likelihood objective.

\begin{algorithm}[H]
\caption{B-Alive training with an online frontier proxy}
\label{alg:balive-training}
\begin{algorithmic}[1]
\REQUIRE Training examples $(x,y)$; width $B$; trie of valid identifiers;
backbone $p_\theta$ and frontier proxy $q_\phi$; parameters $\mu,a,\tau,\lambda$
\FOR{each training epoch $e$}
  \STATE Set the path coefficient $\lambda_e$ for epoch $e$
  \FOR{each mini-batch $\mathcal M$}
    \STATE Run the backbone once with teacher forcing; collect token losses,
    target distributions and history representations
    \STATE Form $\mathcal L_{\mathrm{proxy}}$ from detached backbone distributions
    according to \cref{eq:proxy-align}
    \IF{$\lambda_e=0$}
      \STATE Form the backbone warm-up loss
    \ELSE
      \FOR{each example $(x,y)\in\mathcal M$}
        \STATE Run constrained surrogate beam search with the scorer in
        \cref{eq:scorer}; obtain $\hat b_t$ as in \cref{eq:boundary-hat}
        \STATE Compute $d_t$, $z_t$, $P$, $\pi_t$ and $\Pi_j$ using
        \cref{eq:gap,eq:proxy,eq:pi}
        \STATE Set $w_j=1+T\lambda_e P(1-P)\Pi_j/a$;
        use $w_j=1$ if no depth has a finite boundary
      \ENDFOR
      \STATE Form the batch mean of $T^{-1}\sum_j\sg(w_j)\ell_j$
    \ENDIF
    \STATE Update $\theta$ using the backbone loss and $\phi$ using
    $\mathcal L_{\mathrm{proxy}}$, with independent optimizers
  \ENDFOR
\ENDFOR
\ENSURE Trained backbone $p_\theta$ and frontier proxy $q_\phi$
\end{algorithmic}
\end{algorithm}

We measure retrieval quality with standard constrained beam search
(\cref{sec:exp}) and compare its latency with that of speculative beam
decoding in \cref{tab:speculative}.

\subsection{Speculative Beam Decoding}
\label{app:speculative}

The trained frontier proxy $q_\phi$ can draft several steps ahead
without further training. Following the top-$B$ verification procedure
of \citet{lin2025atspeed}, we batch backbone evaluations across depths
while retaining the backbone's pruning rule.
\begin{enumerate}
\item \emph{Multi-step drafting.} From the current beam
  $\mathcal B_{t-1}$, the proxy proposes continuations several levels
  down the SID prefix tree.
\item \emph{Batched verification.} The backbone scores the current beam
  and the proposed descendants in a single forward pass. We cache the
  resulting next-token distributions $p_\theta(\cdot\mid x,u)$ for
  each prefix $u$. Llama shares the prompt KV cache across drafts.
\item \emph{Top-$B$ selection and fallback.} At each depth, the backbone
  ranks all legal children of the retained parents by cumulative score.
  Only prefixes in the current beam contribute children. If a retained
  prefix was missing from the draft, the backbone scores it before
  expanding the beam.
\end{enumerate}
Given a beam $\mathcal B_{t-1}$ with legal children $\mathcal C_t$,
both decoders apply the same update,
\begin{equation}
\mathcal B_t=\operatorname*{Top\text{-}\mathit{B}}_{u\in\mathcal C_t}S(u),
\end{equation}
where $S$ is the cumulative backbone score. If the draft covers the
entire beam, we skip a sequential backbone pass. Otherwise, we compute
the missing distributions on demand. In exact arithmetic, both
procedures assign the same scores to the same legal children. Starting
from the same root, they therefore retain the same beam at every depth
under identical prefix constraints, tie-breaking, and stopping rules.

In practice, batched and sequential evaluations can differ slightly
due to floating-point rounding. When two prefixes have nearly equal
scores, a small perturbation can reverse their order. At the beam
cutoff, this can also change which prefix survives.

\section{Proofs}
\label{app:proofs}

\subsection{Proof of \texorpdfstring{\cref{prop:max-gap}}{Proposition 1}}
\label{app:proof-maxgap}

Fix an example $(x,y)$ and the beams $\mathcal B_0,\ldots,\mathcal B_T$
produced by beam search with $p_\theta$. We first show that, at a single
depth, the gap $\delta_t$ of \cref{eq:boundary} decides whether a retained
parent passes its child to the next beam, and then chain the depths.

\begin{proof}
\textbf{One depth.}
Let $y_{<t}\in\mathcal B_{t-1}$, so that $y_{\le t}\in\mathcal C_t$.
Beam search keeps the $B$ highest-scoring candidates of $\mathcal C_t$.
Since no two prefix scores tie, the target prefix is kept if and only if
fewer than $B$ of the other candidates outscore it, that is,
\begin{equation}
\begin{aligned}
y_{\le t}\in\mathcal B_t
&\iff\bigl|\{u\in\mathcal C_t\setminus\{y_{\le t}\}:S(u)>S_t(y)\}\bigr|\le B-1\\
&\iff b_t=\operatorname*{max^{(\mathit B)}}_{u\in\mathcal C_t\setminus\{y_{\le t}\}}S(u)<S_t(y)
\iff\delta_t<0.
\end{aligned}
\label{eq:app-one-depth}
\end{equation}
The second equivalence holds because the $B$-th largest competitor score
lies below $S_t(y)$ exactly when at most $B-1$ competitor scores lie
above it; if fewer than $B$ competitors exist, then $b_t=-\infty$ and both
sides of \cref{eq:app-one-depth} hold trivially.

\textbf{All depths.}
Suppose first that $R(x,y)=1$. Then $y_{\le t}\in\mathcal B_t$ for every
$t$, and in particular every parent $y_{<t}$ lies in $\mathcal B_{t-1}$,
with $y_{<1}=\varnothing\in\mathcal B_0$. Applying \cref{eq:app-one-depth}
at each depth gives
$\delta_t<0$ for $t=1,\ldots,T$, and therefore $\max_{t}\delta_t<0$.
Suppose instead that $R(x,y)=0$, and let
$t^\star=\min\{t:y_{\le t}\notin\mathcal B_t\}$ be the first depth at
which the target is pruned. By minimality its parent survived,
$y_{<t^\star}\in\mathcal B_{t^\star-1}$, so \cref{eq:app-one-depth}
applies at $t^\star$ and, scores being distinct, gives $\delta_{t^\star}>0$,
so that $\max_{t}\delta_t\ge\delta_{t^\star}>0$.
The two cases are exhaustive and give opposite signs of the maximum. The
gaps after $t^\star$ remain well defined, because teacher forcing
evaluates $S_t(y)$ at every depth, but they are not needed: the first
violation already determines the outcome. Hence
\begin{equation*}
1-R(x,y)=\Ind\Bigl[\max_{1\le t\le T}\delta_t>0\Bigr].
\qedhere
\end{equation*}
\end{proof}

\subsection{Proof of \texorpdfstring{\cref{prop:weights}}{Proposition 2}}
\label{app:proof-weights}

Fix an example $(x,y)$ with $\mathcal T\neq\varnothing$; if
$\mathcal T=\varnothing$, then $P=0$, $\Pi_j=0$ and $w_j=1$, and the claim
reduces to $\mathcal L_{\textnormal{B-Alive}}=\Lce$, whose gradient equals that
of $\widetilde{\mathcal L}$.

\begin{proof}
\textbf{Dependence on the token losses.}
The boundary enters \cref{eq:gap} through $\sg(b_t)$, so it carries no
gradient, and the remaining term is a partial sum of token losses. Hence
every intermediate quantity depends on $\theta$ only through
$\boldsymbol\ell=(\ell_1,\ldots,\ell_T)$, with
\begin{equation}
\frac{\partial d_t}{\partial\ell_j}=\Ind[j\le t],
\qquad
\frac{\partial z_t}{\partial\ell_j}=\frac{\Ind[j\le t]}{a}.
\label{eq:app-dz}
\end{equation}

\textbf{Smooth maximum and logistic.}
Differentiating \cref{eq:proxy} and using $\sigma'=\sigma(1-\sigma)$ gives
\begin{equation}
\frac{\partial Z}{\partial z_t}
=\frac{\exp(z_t/\tau)}{\sum_{r\in\mathcal T}\exp(z_r/\tau)}=\pi_t,
\qquad
\frac{\partial P}{\partial Z}
=\sigma(Z)\bigl(1-\sigma(Z)\bigr)=P(1-P).
\label{eq:app-dZ}
\end{equation}

\textbf{Chain rule.}
Combining \cref{eq:app-dz,eq:app-dZ} with the definition of $\Pi_j$ in
\cref{eq:pi},
\begin{equation}
\begin{aligned}
\frac{\partial P}{\partial\ell_j}
&=\frac{\partial P}{\partial Z}\sum_{t\in\mathcal T}
\frac{\partial Z}{\partial z_t}\,\frac{\partial z_t}{\partial\ell_j}\\
&=P(1-P)\sum_{t\in\mathcal T}\pi_t\,\frac{\Ind[j\le t]}{a}
=\frac{P(1-P)}{a}\sum_{t\in\mathcal T,\,t\ge j}\pi_t
=\frac{P(1-P)}{a}\,\Pi_j.
\end{aligned}
\label{eq:app-dP}
\end{equation}
Since $\partial\Lce/\partial\ell_j=1/T$ by \cref{eq:ce}, the objective
\cref{eq:objective} has partial derivatives
\begin{equation}
\frac{\partial\mathcal L_{\textnormal{B-Alive}}}{\partial\ell_j}
=\frac1T+\lambda\,\frac{P(1-P)}{a}\,\Pi_j
=\frac1T\Bigl(1+T\lambda\,\frac{P(1-P)}{a}\,\Pi_j\Bigr)
=\frac{w_j}{T}.
\label{eq:app-dL}
\end{equation}

\textbf{From token losses to parameters.}
Because $\mathcal L_{\textnormal{B-Alive}}$ depends on $\theta$ only through
$\boldsymbol\ell$, and $\sg(w_j)$ equals $w_j$ in value but has zero
gradient,
\begin{equation*}
\nabla_\theta\mathcal L_{\textnormal{B-Alive}}
=\sum_{j=1}^{T}\frac{\partial\mathcal L_{\textnormal{B-Alive}}}{\partial\ell_j}\,
\nabla_\theta\ell_j
=\frac1T\sum_{j=1}^{T}w_j\,\nabla_\theta\ell_j
=\nabla_\theta\Bigl(\frac1T\sum_{j=1}^{T}\sg(w_j)\,\ell_j\Bigr)
=\nabla_\theta\widetilde{\mathcal L}.
\qedhere
\end{equation*}
\end{proof}

\subsection{Proof of \texorpdfstring{\cref{prop:fidelity}}{Proposition 3}}
\label{app:fidelity}

Throughout, the example $(x,y)$, the backbone and the surrogate frontiers
$\hat{\mathcal C}_t$ are fixed, so that $\mathcal T$ is common to
$\hat{\boldsymbol b}$ and $\bar{\boldsymbol b}$ and the two boundaries
differ only in how competitors are scored. For a prefix $u$, let
$\rho(u)=e^{S(u)}$ and $\hat\rho(u)=e^{\hat S(u)}$ be its cumulative
probabilities under $p_\theta$ and $\hat p$, and let $r_t=e^{\bar b_t}$ and
$\hat r_t=e^{\hat b_t}$ be the $B$-th largest values of $\rho$ and
$\hat\rho$ on $\hat{\mathcal C}_t\setminus\{y_{\le t}\}$. The proof places
both scorers on a common probability space, bounds their total variation
by the accumulated KL, and transfers this bound to the weights.

\begin{proof}
Call the prefixes in $\hat{\mathcal B}_{t-1}$, $t=1,\ldots,T$, expanded.
Attach to every expanded prefix all of its $|\mathcal V|$ children, and
continue below a child only if it is itself expanded. Because the
conditionals sum to one at every internal node, $\nu(\omega)=\rho(\omega)$
and $\hat\nu(\omega)=\hat\rho(\omega)$ are probability distributions on the
set $\Omega$ of leaves of this tree, and summing over the subtree of any node
$u$ gives $\nu(E_u)=\rho(u)$ and $\hat\nu(E_u)=\hat\rho(u)$, where
$E_u\subseteq\Omega$ collects the leaves extending $u$. Every competitor in
$\hat{\mathcal C}_t$ is a child of an expanded prefix and hence a node of the
tree.

Expanding $\log(\nu/\hat\nu)$ along the path of each leaf and regrouping the
terms by parent $h$ and token $v$, we obtain
\begin{align*}
\operatorname{KL}(\nu\,\|\,\hat\nu)
&=\sum_{\omega\in\Omega}\nu(\omega)\sum_{i\le|\omega|}
\log\frac{p_\theta(\omega_i\mid x,\omega_{<i})}{\hat p(\omega_i\mid x,\omega_{<i})}\\
&=\sum_{t=1}^{T}\sum_{h\in\hat{\mathcal B}_{t-1}}\sum_{v\in\mathcal V}
\nu(E_{h\oplus v})\log\frac{p_\theta(v\mid x,h)}{\hat p(v\mid x,h)}\\
&=\sum_{t=1}^{T}\sum_{h\in\hat{\mathcal B}_{t-1}}\rho(h)\,
\operatorname{KL}\bigl(p_\theta(\cdot\mid x,h)\,\big\|\,\hat p(\cdot\mid x,h)\bigr)\\
&\le\sum_{t=1}^{T}\epsilon_t,
\end{align*}
where we used $\nu(E_{h\oplus v})=\rho(h)\,p_\theta(v\mid x,h)$, the
assumption \cref{eq:kl-assumption}, and $\sum_{h\in\hat{\mathcal B}_{t-1}}\rho(h)\le1$,
since distinct prefixes of equal length are disjoint events. By Pinsker's
inequality, the total variation $\Delta$ between $\nu$ and $\hat\nu$
satisfies $\Delta\le(\frac12\sum_t\epsilon_t)^{1/2}$. In particular
$|\hat\rho(u)-\rho(u)|=|\hat\nu(E_u)-\nu(E_u)|\le\Delta$ for every
competitor, and since the $B$-th largest element of a list is
$1$-Lipschitz in the maximum norm, $|\hat r_t-r_t|\le\Delta$ for all
$t\in\mathcal T$.

It remains to control how the weights respond to the boundaries. Since
$z_t=(b_t-S_t(y)-\mu)/a$, we have $\partial Z/\partial b_t=\pi_t/a$ and
$\partial\Pi_j/\partial b_t=\pi_t(\Ind[t\ge j]-\Pi_j)/(a\tau)$; with
$\sigma''=\sigma'(1-2\sigma)$, $\sigma'\le\frac14$ and $\sum_t\pi_t=1$,
\begin{equation}
\begin{aligned}
\frac{\partial w_j}{\partial b_t}
&=\frac{T\lambda\,\sigma'(Z)\,\pi_t}{a^2}
\Bigl[(1-2\sigma(Z))\,\Pi_j+\frac{\Ind[t\ge j]-\Pi_j}{\tau}\Bigr],\\
\sum_{t\in\mathcal T}\Bigl|\frac{\partial w_j}{\partial b_t}\Bigr|
&\le\frac{T\lambda}{a^2}\Bigl(1+\frac1\tau\Bigr)\sigma'(Z)\sum_{t\in\mathcal T}\pi_t
\le\frac{T\lambda(1+1/\tau)}{4a^2},
\end{aligned}
\label{eq:app-jacobian}
\end{equation}
since the bracket is at most $1+1/\tau$ in absolute value. By the mean
value theorem,
$|w_j(\hat{\boldsymbol b})-w_j(\bar{\boldsymbol b})|\le
T\lambda(1+1/\tau)\max_t|\hat b_t-\bar b_t|/(4a^2)$.

Let $r_{\min}=\min_{t\in\mathcal T}r_t$. If $\Delta\le r_{\min}/2$, then
$\hat r_t\ge r_t/2$, so
$|\hat b_t-\bar b_t|=|\log\hat r_t-\log r_t|\le2\Delta/r_{\min}$ and the
weights differ by at most $T\lambda(1+1/\tau)\,\Delta/(2a^2r_{\min})$.
Otherwise, since $0\le w_j-1\le T\lambda/(4a)$, they differ by at most
$T\lambda/(4a)<T\lambda\,\Delta/(2a\,r_{\min})$. In either case,
\begin{align*}
\max_{1\le j\le T}\bigl|w_j(\hat{\boldsymbol b})-w_j(\bar{\boldsymbol b})\bigr|
&\le\frac{T\lambda\,\Delta}{2a\,r_{\min}}\max\Bigl\{1,\frac{1+1/\tau}{a}\Bigr\}\\
&\le C\sqrt{\textstyle\sum_{t}\epsilon_t},
\qquad
C=\frac{T\lambda}{2\sqrt2\,a\,r_{\min}}\max\Bigl\{1,\frac{1+1/\tau}{a}\Bigr\}.
\qedhere
\end{align*}
\end{proof}

\paragraph{A constant determined by the target path.}
The constant $C$ depends on the boundaries through $r_{\min}$. When $a\le1$
and $a\tau\le1$, this dependence can be removed by following the boundary
along the mixture $\nu_\alpha=(1-\alpha)\nu+\alpha\hat\nu$,
$\alpha\in[0,1]$, instead of comparing its endpoints. Let $\tilde r_t(\alpha)$ be
the $B$-th largest value of $\nu_\alpha(E_u)$ over the competitors at depth
$t$, so that $\tilde r_t(0)=r_t$ and $\tilde r_t(1)=\hat r_t$. Each $\nu_\alpha(E_u)$ is
positive and affine in $\alpha$, so $\tilde r_t$ is continuous and piecewise
affine, with slope $(\hat\nu-\nu)(E_{u_t(\alpha)})$ for a competitor
$u_t(\alpha)$ attaining the $B$-th rank. With
$J_{j,t}=\partial w_j/\partial\tilde r_t=\tilde r_t^{-1}\,\partial w_j/\partial b_t$, the
chain rule gives
\begin{align*}
w_j(\hat{\boldsymbol b})-w_j(\bar{\boldsymbol b})
&=\int_0^1\sum_{t\in\mathcal T}J_{j,t}\bigl(\tilde{\boldsymbol r}(\alpha)\bigr)\,
(\hat\nu-\nu)\bigl(E_{u_t(\alpha)}\bigr)\,d\alpha\\
&=\int_0^1\bigl(\mathbb E_{\hat\nu}F_\alpha-\mathbb E_{\nu}F_\alpha\bigr)\,d\alpha,
\qquad
F_\alpha=\sum_{t\in\mathcal T}J_{j,t}\bigl(\tilde{\boldsymbol r}(\alpha)\bigr)\,
\Ind_{E_{u_t(\alpha)}},
\end{align*}
and since $|\mathbb E_{\hat\nu}F-\mathbb E_\nu F|\le\Delta(\max F-\min F)
\le\Delta\sum_t|J_{j,t}|$, it suffices to bound $\sum_t|J_{j,t}|$
uniformly in $\tilde{\boldsymbol r}$. Write $k=1/(a\tau)\ge1$ and
$c_t=e^{-k(S_t(y)+\mu)}$, so that $\pi_t=c_t\tilde r_t^{\,k}/\sum_rc_r\tilde r_r^{\,k}$ and
$e^{aZ}=(\sum_rc_r\tilde r_r^{\,k})^{1/k}$. Then the first line of \cref{eq:app-jacobian} and H\"older's
inequality with exponents $k/(k-1)$ and $k$ give
\begin{align*}
\sum_{t\in\mathcal T}|J_{j,t}|
&\le\frac{T\lambda(1+1/\tau)}{a^2}\,\sigma'(Z)\sum_{t\in\mathcal T}\frac{\pi_t}{\tilde r_t}\\
&=\frac{T\lambda(1+1/\tau)}{a^2}\,\sigma'(Z)\,
\frac{\sum_tc_t\tilde r_t^{\,k-1}}{\sum_rc_r\tilde r_r^{\,k}}\\
&\le\frac{T\lambda(1+1/\tau)}{a^2}\,D\,\sigma'(Z)\,e^{-aZ}
\le\frac{T\lambda(1+1/\tau)}{a^2}\,D\,\Gamma_a,
\end{align*}
where $D=(\sum_tc_t)^{1/k}=e^{-\mu}(\sum_{t\in\mathcal T}e^{-S_t(y)/(a\tau)})^{a\tau}$,
and the last step uses $\sigma'(Z)e^{-aZ}=e^{(1-a)Z}/(1+e^Z)^2\le\Gamma_a=
\frac14(1-a)^{1-a}(1+a)^{1+a}$, with $0^0=1$. Combined with
Pinsker's inequality, this yields
$\max_j|w_j(\hat{\boldsymbol b})-w_j(\bar{\boldsymbol b})|\le C'\sqrt{\sum_t\epsilon_t}$
with $C'=T\lambda(1+1/\tau)\,D\,\Gamma_a/(\sqrt2\,a^2)$, a constant that
depends on the example only through the target scores $S_t(y)$ and requires
no lower bound on the boundaries.

\section{Experimental Details}
\label{app:results}

\subsection{Datasets and Training Protocol}
\label{app:data}

\paragraph{Datasets.}
\Cref{tab:datasets} gives statistics for the four benchmarks in
\cref{sec:exp-setup}: Office, Grocery, and Beauty from Amazon
Reviews,\footnote{\url{https://jmcauley.ucsd.edu/data/amazon/links.html}}
and Yelp.\footnote{\url{https://www.yelp.com/dataset}}

\paragraph{Semantic identifiers.}
In RQ-KMeans, let $\mathbf r_0=\mathbf e$ be the item embedding. Level
$t$ selects a code from its codebook $\mathcal E_t$ and passes the
residual to the next level:
\begin{equation}
\mathbf c_t=\operatorname*{argmin}_{\mathbf c\in\mathcal E_t}\|\mathbf r_{t-1}-\mathbf c\|_2^2,
\qquad \mathbf r_t=\mathbf r_{t-1}-\mathbf c_t.
\end{equation}

\paragraph{Optimization.}
We train on NVIDIA GeForce RTX 4090 GPUs. The backbone and frontier
proxy use separate AdamW optimizers. The proxy tracks the backbone
through \cref{eq:proxy-align}. We report means and sample standard deviations
over seeds 42--44 for the main comparison and use seed 42 for the
diagnostic analyses.

\paragraph{Evaluation metrics.}
Let $r$ be the rank of the held-out target SID in the final beam
$\mathcal B_T$, with $r=\infty$ if it is absent. We average the following
per-user scores:
\begin{equation}
\operatorname{R@}B=\Ind[r\le B],\qquad
\operatorname{N@}B=
\begin{cases}
1/\log_2(r+1), & r\le B,\\
0, & r>B.
\end{cases}
\end{equation}

\begin{table}[H]
\caption{Statistics of the four sequential recommendation benchmarks after 5-core filtering.}
\label{tab:datasets}
\centering
\small
\setlength{\tabcolsep}{8pt}
\begin{tabular*}{0.74\linewidth}{@{\extracolsep{\fill}}lrrrr@{}}
\toprule
\textbf{Dataset} & \textbf{\# Users} & \textbf{\# Items} & \textbf{\# Interactions} & \textbf{Density} \\
\midrule
Office  &  4,905 &  2,420 &  53,258 & 0.45\% \\
Grocery & 14,681 &  8,713 & 151,254 & 0.12\% \\
Beauty  & 22,363 & 12,101 & 198,502 & 0.07\% \\
Yelp    & 30,431 & 20,033 & 316,354 & 0.05\% \\
\bottomrule
\end{tabular*}
\end{table}

\subsection{Ablation Variants}
\label{app:ablation}
\looseness=-1
Each variant in \cref{fig:ablation} changes one component of B-Alive
while keeping the remaining settings fixed:
\emph{Fixed cutoff} replaces the example-adaptive boundary $\hat b_t$ with
a constant score threshold;
\emph{Greedy tail} estimates deep competition via greedy expansion using teacher-forced logits without
a learned proxy;
\emph{w/o sigmoid (hinge)} replaces $\sigma(Z)$ in \cref{eq:proxy} with an
unbounded hinge loss $\max(0,Z)$;
\emph{Batch mean} replaces each example's weight vector $(w_1,\dots,w_T)$
with its per-depth average across the mini-batch;
\emph{Joint shuffle} randomly permutes full weight vectors across examples
within the mini-batch; and
\emph{Pressure shuffle} randomly permutes only the scalar boundary gate
$P(1-P)/a$ across examples while preserving each example's own bottleneck
credit $\Pi_j$.

\subsection{Baseline Implementations}
\label{app:baselines}

\paragraph{Cross-entropy (CE).}
We use the teacher-forced target loss in \cref{eq:ce}, with softmax
normalization over \mbox{the full vocabulary.}

\paragraph{Information Gain-based Decisiveness (IGD).}
We use IGD only during training~\citep{lin2025igd}. The number of catalog
items consistent with each SID prefix determines the prefix-level
information gain. These gains determine the weights on the
target-token losses,
\begin{equation}
\mathcal L_{\mathrm{IGD}}=\frac1T\sum_{t=1}^{T}
w_t^{\mathrm{IGD}}\,\ell_t.
\end{equation}
Decoding uses standard constrained beam search without IGD score
adjustments.

\paragraph{Masked Softmax Loss (MSL).}
We normalize the next-token softmax only over the legal children
$\mathcal A(y_{<t})$ of the target prefix~\citep{wang2025msl}. With
pre-softmax logit $f_\theta(v)$ and temperature $\gamma$,
\begin{equation}
\ell_t^{\mathrm{MSL}}=-\log
\frac{\exp(f_\theta(y_t)/\gamma)}
{\sum_{v\in\mathcal A(y_{<t})}\exp(f_\theta(v)/\gamma)}.
\end{equation}
We sum the resulting losses over target positions.

\paragraph{Softmax Direct Preference Optimization (S-DPO).}
We initialize the policy and frozen reference from the same CE-trained
model for each dataset, backbone, and seed
\citep{chen2024softmax}. For each example, we draw a set $\mathcal N$
of negatives uniformly without replacement from the catalog,
excluding the target. With the scaled log ratio
$g_\theta(x,y')=\beta_{\mathrm{DPO}}\log[p_\theta(y'\mid x)/p_{\mathrm{ref}}(y'\mid x)]$,
the loss is
\begin{equation}
\mathcal L_{\mathrm{S\text{-}DPO}}=-\log
\frac{\exp g_\theta(x,y)}{\exp g_\theta(x,y)+
\sum_{y^-\in\mathcal N}\exp g_\theta(x,y^-)}.
\end{equation}
The training-cost comparison uses the shared-prefix
implementation (\cref{tab:training-efficiency-full}).

\paragraph{BEAR.}
We use the full-vocabulary CE variant of BEAR~\citep{yang2026bear}:
the local threshold is computed over legal continuations of the
ground-truth prefix, while CE itself is normalized over the full
vocabulary. The sibling comparison uses the beam width $B$. With $\beta_t^{B}$ the
$B$-th largest next-token probability under the target prefix, the sibling
gap is $\delta_t^{\mathrm{sib}}=\log\beta_t^{B}-s_t(y)$, and the detached
token weights take the form
\begin{equation}
u_t=1+\lambda_{\mathrm{BEAR}}\sigma(-\delta_t^{\mathrm{sib}}/\xi),
\qquad
\mathcal L_{\mathrm{BEAR}}=\sum_t\operatorname{sg}(\bar u_t)\ell_t,
\end{equation}
where $\bar u_t$ is the normalized weight. The local threshold is used
where enough legal siblings are available.

\paragraph{APAO.}
The pointwise objective~\citep{yu2026apao} adds a weighted mean of the
length-normalized prefix losses to CE. The weights are shared across
each batch and updated multiplicatively using the normalized mean
loss at each depth:
\begin{equation}
\bar L_t=\frac{1}{|\mathcal M|}\sum_{y\in\mathcal M}\frac{-S_t(y)}{t},
\qquad
\widetilde L_t=\frac{\bar L_t}{\sum_r\bar L_r},
\qquad
\omega_t^{+}=
\frac{\omega_t\exp(\eta\widetilde L_t)}
{\sum_r\omega_r\exp(\eta\widetilde L_r)}.
\end{equation}
The pairwise variant compares the target prefix against sampled
negative item prefixes at each depth and is included in the
training-cost comparison.

\section{Additional Results}
\label{app:additional}

\subsection{Overall NDCG Results}
\label{app:ndcg}

\Cref{tab:overall-ndcg} complements \cref{tab:overall} with NDCG at the
same beam widths. Relative to the strongest baseline for each metric
and setting, B-Alive improves NDCG by 2.73\% on TIGER and 4.44\% on Llama
on average, compared with 3.83\% and 6.68\% for Recall. This is
consistent with the objective: B-Alive directly encourages at-risk target
prefixes to survive, while NDCG also depends on the target's position
in the final beam.

\begin{table}[H]
\caption{Overall NDCG performance (\%, mean over three random seeds; subscripts give the standard deviation). The best mean in each column and backbone is in \textbf{bold}, and the second-best is \underline{underlined}. Ties at the reported precision receive the same marking.}
\label{tab:overall-ndcg}
\centering
\scriptsize
\setlength{\tabcolsep}{2.0pt}
\resizebox{\textwidth}{!}{%
\begin{tabular}{@{}c@{\hspace{3pt}}l *{3}{c}!{\hspace{2pt}{\color{black!28}\vrule width 0.35pt\relax}\hspace{2pt}}*{3}{c}!{\hspace{2pt}{\color{black!28}\vrule width 0.35pt\relax}\hspace{2pt}}*{3}{c}!{\hspace{2pt}{\color{black!28}\vrule width 0.35pt\relax}\hspace{2pt}}*{3}{c}@{}}
\toprule
& \multirow{2}{*}{\textbf{Method}}
& \multicolumn{3}{c!{\hspace{2pt}{\color{black!28}\vrule width 0.35pt\relax}\hspace{2pt}}}{\bbname{Office}}
& \multicolumn{3}{c!{\hspace{2pt}{\color{black!28}\vrule width 0.35pt\relax}\hspace{2pt}}}{\bbname{Grocery}}
& \multicolumn{3}{c!{\hspace{2pt}{\color{black!28}\vrule width 0.35pt\relax}\hspace{2pt}}}{\bbname{Beauty}}
& \multicolumn{3}{c}{\bbname{Yelp}} \\
\cmidrule(lr){3-5}\cmidrule(lr){6-8}\cmidrule(lr){9-11}\cmidrule(lr){12-14}
& & \kk{N@10} & \kk{N@20} & \kk{N@40} & \kk{N@10} & \kk{N@20} & \kk{N@40} & \kk{N@10} & \kk{N@20} & \kk{N@40} & \kk{N@10} & \kk{N@20} & \kk{N@40} \\
\midrule
\multirow{7}{*}{\rotatebox{90}{\bbname{TIGER}}}
& CE
& 2.95\std{0.32} & 4.04\std{0.31} & 5.44\std{0.37} & 3.95\std{0.04} & 5.04\std{0.09} & 6.17\std{0.10} & 3.17\std{0.07} & 4.02\std{0.09} & 4.89\std{0.05} & 1.98\std{0.06} & 2.66\std{0.08} & 3.50\std{0.09} \\
& IGD
& 2.90\std{0.06} & 3.98\std{0.06} & 5.31\std{0.06} & \underline{4.03}\std{0.08} & 5.13\std{0.07} & \underline{6.25}\std{0.07} & 3.18\std{0.06} & 4.02\std{0.05} & 4.92\std{0.04} & 1.97\std{0.05} & 2.62\std{0.06} & 3.47\std{0.06} \\
& MSL
& \underline{3.27}\std{0.08} & \underline{4.36}\std{0.05} & \underline{5.69}\std{0.08} & 3.95\std{0.08} & 4.97\std{0.06} & 6.06\std{0.09} & \underline{3.28}\std{0.02} & \underline{4.09}\std{0.02} & \underline{4.94}\std{0.06} & \underline{2.05}\std{0.01} & \underline{2.72}\std{0.03} & \underline{3.52}\std{0.02} \\
& S-DPO
& 3.12\std{0.13} & 4.20\std{0.13} & 5.55\std{0.06} & 3.73\std{0.02} & 4.81\std{0.03} & 5.92\std{0.07} & 2.84\std{0.07} & 3.70\std{0.08} & 4.62\std{0.05} & 1.68\std{0.05} & 2.28\std{0.04} & 3.02\std{0.04} \\
& BEAR
& 3.03\std{0.11} & 4.00\std{0.23} & 5.40\std{0.15} & 3.94\std{0.07} & \textbf{5.15}\std{0.12} & 6.23\std{0.09} & 3.26\std{0.06} & 4.08\std{0.05} & \underline{4.94}\std{0.06} & 2.00\std{0.06} & 2.68\std{0.05} & 3.51\std{0.03} \\
& APAO\textsuperscript{pt}
& 3.16\std{0.08} & 4.26\std{0.04} & 5.64\std{0.06} & 3.92\std{0.03} & 4.99\std{0.03} & 6.15\std{0.04} & 3.21\std{0.05} & 4.07\std{0.08} & \underline{4.94}\std{0.06} & 1.89\std{0.04} & 2.55\std{0.04} & 3.43\std{0.07} \\
\cmidrule(l{2pt}r){2-14}
& \cellcolor{ours}\textbf{B-Alive}
& \cellcolor{ours}\textbf{3.46}\std{0.15} & \cellcolor{ours}\textbf{4.50}\std{0.19} & \cellcolor{ours}\textbf{5.76}\std{0.16} & \cellcolor{ours}\textbf{4.11}\std{0.13} & \cellcolor{ours}\underline{5.14}\std{0.15} & \cellcolor{ours}\textbf{6.31}\std{0.15} & \cellcolor{ours}\textbf{3.49}\std{0.11} & \cellcolor{ours}\textbf{4.24}\std{0.01} & \cellcolor{ours}\textbf{5.09}\std{0.03} & \cellcolor{ours}\textbf{2.15}\std{0.06} & \cellcolor{ours}\textbf{2.73}\std{0.05} & \cellcolor{ours}\textbf{3.58}\std{0.03} \\
\midrule
\multirow{7}{*}{\rotatebox{90}{\bbname{Llama}}}
& CE
& 2.20\std{0.10} & 3.07\std{0.16} & 4.17\std{0.22} & 3.34\std{0.04} & 4.22\std{0.05} & 5.11\std{0.07} & 2.71\std{0.10} & 3.44\std{0.10} & 4.21\std{0.11} & 1.19\std{0.03} & 1.63\std{0.04} & 2.25\std{0.05} \\
& IGD
& 2.47\std{0.18} & 3.28\std{0.18} & 4.30\std{0.17} & 3.55\std{0.15} & 4.43\std{0.15} & 5.35\std{0.15} & 2.67\std{0.10} & 3.38\std{0.10} & 4.13\std{0.13} & 1.18\std{0.03} & 1.63\std{0.02} & 2.24\std{0.02} \\
& MSL
& 2.29\std{0.16} & 3.04\std{0.14} & 4.13\std{0.09} & 3.33\std{0.09} & 4.20\std{0.13} & 5.14\std{0.12} & 2.54\std{0.18} & 3.25\std{0.16} & 4.04\std{0.15} & 1.25\std{0.03} & 1.72\std{0.04} & \underline{2.29}\std{0.06} \\
& S-DPO
& 2.28\std{0.08} & 3.22\std{0.13} & 4.29\std{0.10} & 3.53\std{0.03} & 4.41\std{0.04} & 5.29\std{0.01} & \underline{2.81}\std{0.03} & \underline{3.52}\std{0.06} & \underline{4.30}\std{0.05} & \underline{1.30}\std{0.02} & \underline{1.75}\std{0.03} & \textbf{2.35}\std{0.01} \\
& BEAR
& 2.18\std{0.06} & 2.85\std{0.21} & 4.04\std{0.11} & 3.52\std{0.05} & 4.28\std{0.11} & 5.17\std{0.16} & 2.76\std{0.05} & 3.48\std{0.06} & 4.18\std{0.11} & 1.17\std{0.05} & 1.68\std{0.07} & 2.28\std{0.07} \\
& APAO\textsuperscript{pt}
& \underline{2.48}\std{0.12} & \underline{3.49}\std{0.07} & \underline{4.63}\std{0.06} & \underline{3.56}\std{0.13} & \underline{4.50}\std{0.18} & \underline{5.49}\std{0.16} & \underline{2.81}\std{0.07} & \underline{3.52}\std{0.08} & 4.27\std{0.10} & 1.23\std{0.04} & 1.67\std{0.05} & \underline{2.29}\std{0.03} \\
\cmidrule(l{2pt}r){2-14}
& \cellcolor{ours}\textbf{B-Alive}
& \cellcolor{ours}\textbf{2.88}\std{0.05} & \cellcolor{ours}\textbf{3.78}\std{0.10} & \cellcolor{ours}\textbf{5.06}\std{0.28} & \cellcolor{ours}\textbf{3.60}\std{0.09} & \cellcolor{ours}\textbf{4.57}\std{0.08} & \cellcolor{ours}\textbf{5.59}\std{0.12} & \cellcolor{ours}\textbf{3.09}\std{0.10} & \cellcolor{ours}\textbf{3.68}\std{0.10} & \cellcolor{ours}\textbf{4.35}\std{0.06} & \cellcolor{ours}\textbf{1.31}\std{0.08} & \cellcolor{ours}\textbf{1.77}\std{0.04} & \cellcolor{ours}\underline{2.29}\std{0.03} \\
\bottomrule
\end{tabular}}
\end{table}

\subsection{Target Pruning by Dataset}
\label{app:pr-by-dataset}

\begin{figure}[H]
\centering
\includegraphics[width=\linewidth]{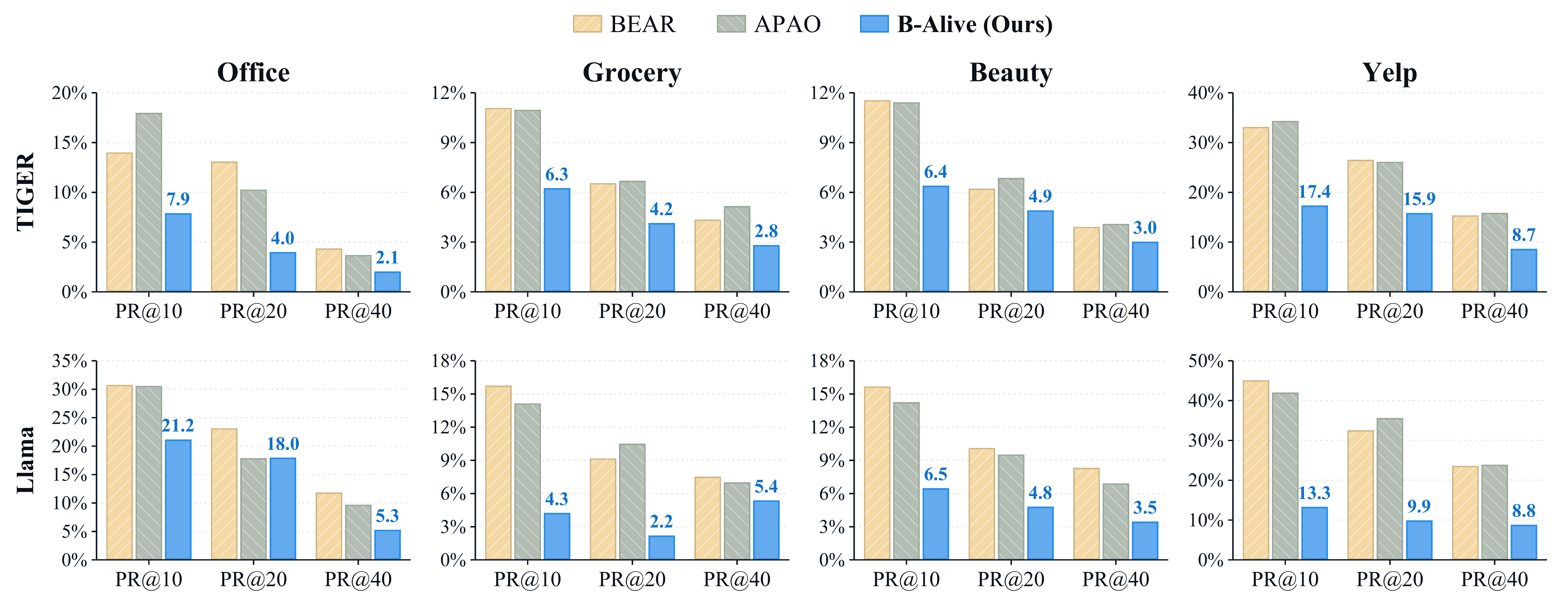}
\caption{Target pruning rates across datasets and beam widths for TIGER
(top) and Llama (bottom), evaluated with seed~42. Lower is better.}
\label{fig:pr-by-dataset}
\end{figure}

B-Alive achieves the lowest pruning rate in 23 of the 24 settings
across backbones, datasets, and beam widths (\cref{fig:pr-by-dataset}).
The only exception is Llama on Office at $B=20$, where B-Alive's
pruning rate is 0.09 percentage points higher than that of
APAO\textsuperscript{pt}
(17.98\% vs.\ 17.89\%).

\clearpage
\subsection{Exact Full-Catalog Ranking}
\label{sec:exact-ranking}

To test whether beam alignment compromises ranking quality, we rank all
distinct valid SIDs by their joint probabilities without beam search. Across the
four datasets, B-Alive achieves the highest average Recall and ranks first
or ties for first in average NDCG at every cutoff on both backbones
(Tables~\ref{tab:exact-recall} and~\ref{tab:exact-ndcg}). These averages
show no overall ranking penalty, although BEAR leads on both metrics
at every cutoff on Llama/Yelp.

When target prefixes comfortably clear the early pruning boundaries,
the final step can become the bottleneck. At this depth, complete items
on the frontier compete on joint probability. B-Alive gives more additional
weight to targets near the cutoff than to those already near the top,
which may explain why its gains are clearer for Recall than for NDCG.
On Llama, for example,
B-Alive improves average R@20 over APAO\textsuperscript{pt} from 8.13\%
to 8.30\%, while both methods reach 3.43\% on N@20 at the reported
precision.

\begin{table}[H]
\caption{Exact full-catalog Recall (\%). Avg denotes the
unweighted mean across four datasets. The best and
second-best results are \textbf{bold} and
\underline{underlined}, respectively.}
\label{tab:exact-recall}
\centering
\begingroup
\scriptsize
\setlength{\tabcolsep}{2.0pt}
\renewcommand{\arraystretch}{1.24}
\resizebox{\linewidth}{!}{%
\begin{tabular}{@{}c@{\hspace{3pt}}l *{3}{c}!{\hspace{2pt}{\color{black!28}\vrule width 0.35pt\relax}\hspace{2pt}}*{3}{c}!{\hspace{2pt}{\color{black!28}\vrule width 0.35pt\relax}\hspace{2pt}}*{3}{c}!{\hspace{2pt}{\color{black!28}\vrule width 0.35pt\relax}\hspace{2pt}}*{3}{c}!{\hspace{2pt}{\color{black!28}\vrule width 0.35pt\relax}\hspace{2pt}}*{3}{c}@{}}
\toprule
& \multirow{2}{*}{\textbf{Method}}
& \multicolumn{3}{c!{\hspace{2pt}{\color{black!28}\vrule width 0.35pt\relax}\hspace{2pt}}}{\bbname{Office}}
& \multicolumn{3}{c!{\hspace{2pt}{\color{black!28}\vrule width 0.35pt\relax}\hspace{2pt}}}{\bbname{Grocery}}
& \multicolumn{3}{c!{\hspace{2pt}{\color{black!28}\vrule width 0.35pt\relax}\hspace{2pt}}}{\bbname{Beauty}}
& \multicolumn{3}{c!{\hspace{2pt}{\color{black!28}\vrule width 0.35pt\relax}\hspace{2pt}}}{\bbname{Yelp}}
& \multicolumn{3}{c}{\bbname{Avg}} \\
\cmidrule(lr){3-5}\cmidrule(lr){6-8}\cmidrule(lr){9-11}\cmidrule(lr){12-14}\cmidrule(lr){15-17}
& & \kk{R@10} & \kk{R@20} & \kk{R@40} & \kk{R@10} & \kk{R@20} & \kk{R@40} & \kk{R@10} & \kk{R@20} & \kk{R@40} & \kk{R@10} & \kk{R@20} & \kk{R@40} & \kk{R@10} & \kk{R@20} & \kk{R@40} \\
\midrule
\multirow{4}{*}{\rotatebox{90}{\bbname{TIGER}}}
& CE
& {5.99} & {10.15} & {16.86}
& \underline{7.88} & \underline{12.11} & \underline{17.70}
& {6.27} & {9.47} & {13.52}
& \textbf{4.53} & \textbf{7.04} & {10.71}
& {6.17} & {9.69} & {14.70} \\
& BEAR
& {6.40} & {9.81} & {17.29}
& {7.86} & {12.05} & {17.49}
& \underline{6.31} & {9.41} & {13.80}
& \underline{4.46} & \textbf{7.04} & \textbf{10.87}
& \underline{6.26} & {9.58} & {14.86} \\
& APAO\textsuperscript{pt}
& \underline{6.69} & \underline{10.91} & \underline{17.57}
& {7.82} & {12.00} & {17.51}
& {6.30} & \underline{9.57} & \underline{13.85}
& {4.18} & {6.69} & {10.63}
& {6.25} & \underline{9.79} & \underline{14.89} \\
\cmidrule(l{2pt}r){2-17}
& \cellcolor{ours}\textbf{B-Alive}
& \cellcolor{ours}\textbf{7.22} & \cellcolor{ours}\textbf{11.21} & \cellcolor{ours}\textbf{17.84}
& \cellcolor{ours}\textbf{8.17} & \cellcolor{ours}\textbf{12.47} & \cellcolor{ours}\textbf{17.81}
& \cellcolor{ours}\textbf{6.70} & \cellcolor{ours}\textbf{9.81} & \cellcolor{ours}\textbf{14.02}
& \cellcolor{ours}{4.31} & \cellcolor{ours}\underline{6.80} & \cellcolor{ours}\underline{10.81}
& \cellcolor{ours}\textbf{6.60} & \cellcolor{ours}\textbf{10.07} & \cellcolor{ours}\textbf{15.12} \\
\midrule
\multirow{4}{*}{\rotatebox{90}{\bbname{Llama}}}
& CE
& {4.91} & {7.97} & {13.15}
& {6.50} & {10.17} & {14.49}
& {5.08} & {7.89} & {11.35}
& {2.76} & \underline{4.70} & \underline{7.47}
& {4.81} & {7.68} & {11.61} \\
& BEAR
& {4.51} & {7.40} & {13.25}
& {6.87} & {10.10} & {14.39}
& {5.22} & {7.86} & {11.28}
& \textbf{2.86} & \textbf{4.75} & \textbf{7.59}
& {4.86} & {7.53} & {11.63} \\
& APAO\textsuperscript{pt}
& \underline{5.46} & \underline{8.89} & \underline{14.27}
& \underline{6.98} & \textbf{10.89} & \textbf{15.43}
& \underline{5.55} & \underline{8.21} & \underline{11.82}
& {2.72} & {4.54} & {7.39}
& \underline{5.18} & \underline{8.13} & \underline{12.23} \\
\cmidrule(l{2pt}r){2-17}
& \cellcolor{ours}\textbf{B-Alive}
& \cellcolor{ours}\textbf{5.87} & \cellcolor{ours}\textbf{9.30} & \cellcolor{ours}\textbf{15.74}
& \cellcolor{ours}\textbf{7.21} & \cellcolor{ours}\underline{10.76} & \cellcolor{ours}\underline{15.16}
& \cellcolor{ours}\textbf{5.71} & \cellcolor{ours}\textbf{8.55} & \cellcolor{ours}\textbf{12.37}
& \cellcolor{ours}\underline{2.79} & \cellcolor{ours}{4.59} & \cellcolor{ours}{7.21}
& \cellcolor{ours}\textbf{5.39} & \cellcolor{ours}\textbf{8.30} & \cellcolor{ours}\textbf{12.62} \\
\bottomrule
\end{tabular}
}\par
\endgroup
\end{table}

\begin{table}[H]
\caption{Exact full-catalog NDCG (\%). Avg denotes the
unweighted mean across four datasets. The best and
second-best results are \textbf{bold} and
\underline{underlined}, respectively.}
\label{tab:exact-ndcg}
\centering
\begingroup
\scriptsize
\setlength{\tabcolsep}{2.0pt}
\renewcommand{\arraystretch}{1.24}
\resizebox{\linewidth}{!}{%
\begin{tabular}{@{}c@{\hspace{3pt}}l *{3}{c}!{\hspace{2pt}{\color{black!28}\vrule width 0.35pt\relax}\hspace{2pt}}*{3}{c}!{\hspace{2pt}{\color{black!28}\vrule width 0.35pt\relax}\hspace{2pt}}*{3}{c}!{\hspace{2pt}{\color{black!28}\vrule width 0.35pt\relax}\hspace{2pt}}*{3}{c}!{\hspace{2pt}{\color{black!28}\vrule width 0.35pt\relax}\hspace{2pt}}*{3}{c}@{}}
\toprule
& \multirow{2}{*}{\textbf{Method}}
& \multicolumn{3}{c!{\hspace{2pt}{\color{black!28}\vrule width 0.35pt\relax}\hspace{2pt}}}{\bbname{Office}}
& \multicolumn{3}{c!{\hspace{2pt}{\color{black!28}\vrule width 0.35pt\relax}\hspace{2pt}}}{\bbname{Grocery}}
& \multicolumn{3}{c!{\hspace{2pt}{\color{black!28}\vrule width 0.35pt\relax}\hspace{2pt}}}{\bbname{Beauty}}
& \multicolumn{3}{c!{\hspace{2pt}{\color{black!28}\vrule width 0.35pt\relax}\hspace{2pt}}}{\bbname{Yelp}}
& \multicolumn{3}{c}{\bbname{Avg}} \\
\cmidrule(lr){3-5}\cmidrule(lr){6-8}\cmidrule(lr){9-11}\cmidrule(lr){12-14}\cmidrule(lr){15-17}
& & \kk{N@10} & \kk{N@20} & \kk{N@40} & \kk{N@10} & \kk{N@20} & \kk{N@40} & \kk{N@10} & \kk{N@20} & \kk{N@40} & \kk{N@10} & \kk{N@20} & \kk{N@40} & \kk{N@10} & \kk{N@20} & \kk{N@40} \\
\midrule
\multirow{4}{*}{\rotatebox{90}{\bbname{TIGER}}}
& CE
& {2.87} & {3.91} & {5.28}
& {4.11} & \underline{5.17} & \underline{6.31}
& {3.35} & {4.16} & {4.98}
& \textbf{2.32} & \textbf{2.95} & \underline{3.69}
& {3.16} & {4.05} & {5.07} \\
& BEAR
& {3.19} & {3.87} & {5.59}
& \underline{4.13} & {5.10} & {6.19}
& \underline{3.36} & {4.09} & {5.02}
& \textbf{2.32} & \textbf{2.95} & \textbf{3.70}
& \underline{3.25} & {4.00} & {5.12} \\
& APAO\textsuperscript{pt}
& \underline{3.31} & \underline{4.36} & \underline{5.72}
& {4.01} & {5.07} & {6.19}
& {3.35} & \underline{4.18} & \underline{5.05}
& {2.21} & {2.84} & {3.64}
& {3.22} & \underline{4.11} & \underline{5.15} \\
\cmidrule(l{2pt}r){2-17}
& \cellcolor{ours}\textbf{B-Alive}
& \cellcolor{ours}\textbf{3.68} & \cellcolor{ours}\textbf{4.54} & \cellcolor{ours}\textbf{5.74}
& \cellcolor{ours}\textbf{4.27} & \cellcolor{ours}\textbf{5.33} & \cellcolor{ours}\textbf{6.43}
& \cellcolor{ours}\textbf{3.62} & \cellcolor{ours}\textbf{4.29} & \cellcolor{ours}\textbf{5.10}
& \cellcolor{ours}\underline{2.29} & \cellcolor{ours}\underline{2.86} & \cellcolor{ours}\textbf{3.70}
& \cellcolor{ours}\textbf{3.47} & \cellcolor{ours}\textbf{4.25} & \cellcolor{ours}\textbf{5.24} \\
\midrule
\multirow{4}{*}{\rotatebox{90}{\bbname{Llama}}}
& CE
& {2.43} & {3.19} & {4.24}
& {3.44} & {4.36} & {5.25}
& {2.70} & {3.41} & {4.12}
& \underline{1.44} & \underline{1.93} & \underline{2.49}
& {2.50} & \underline{3.22} & {4.02} \\
& BEAR
& {2.31} & {2.72} & {4.07}
& {3.68} & {4.37} & {5.37}
& {2.84} & {3.45} & {4.08}
& \textbf{1.49} & \textbf{1.99} & \textbf{2.55}
& {2.58} & {3.13} & {4.02} \\
& APAO\textsuperscript{pt}
& \underline{2.59} & \underline{3.44} & \underline{4.53}
& \textbf{3.78} & \textbf{4.77} & \textbf{5.70}
& \underline{2.96} & \underline{3.63} & \underline{4.36}
& {1.42} & {1.88} & {2.46}
& \underline{2.69} & \textbf{3.43} & \underline{4.26} \\
\cmidrule(l{2pt}r){2-17}
& \cellcolor{ours}\textbf{B-Alive}
& \cellcolor{ours}\textbf{2.89} & \cellcolor{ours}\textbf{3.64} & \cellcolor{ours}\textbf{4.96}
& \cellcolor{ours}\underline{3.73} & \cellcolor{ours}\underline{4.47} & \cellcolor{ours}\underline{5.59}
& \cellcolor{ours}\textbf{3.15} & \cellcolor{ours}\textbf{3.77} & \cellcolor{ours}\textbf{4.42}
& \cellcolor{ours}\underline{1.44} & \cellcolor{ours}{1.85} & \cellcolor{ours}{2.32}
& \cellcolor{ours}\textbf{2.80} & \cellcolor{ours}\textbf{3.43} & \cellcolor{ours}\textbf{4.32} \\
\bottomrule
\end{tabular}
}\par
\endgroup
\end{table}

\clearpage
\subsection{Training Cost}
\label{app:cost}

We compare methods at the same effective batch size. To report cost
per optimizer step, we multiply each method's measured microbatch
cost by its number of gradient accumulation steps.
For each backbone, objective, and beam width, measured
FLOPs vary by at most 0.01\% across datasets, so the table reports one
rounded value.

\begin{table}[H]
\caption{Training cost per optimizer step. Step time is the mean $\pm$
standard deviation over four datasets (for BEAR, also over three beam
widths). Ratios are relative to CE.}
\label{tab:training-efficiency-full}
\centering
\small
\setlength{\tabcolsep}{7.9pt}
\renewcommand{\arraystretch}{1.05}
\begin{tabular}{@{}ll rr rr c rr rr@{}}
\toprule
& & \multicolumn{4}{c}{\textbf{TIGER}} & & \multicolumn{4}{c}{\textbf{Llama}} \\
\cmidrule(lr){3-6}\cmidrule(lr){8-11}
\textbf{Regime} & \textbf{Method} & GFLOPs & & ms/step & & & GFLOPs & & ms/step & \\
\midrule
\multirow{5}{*}{Single-pass}
& CE                       & 1298 & 1.00\texttimes & 426\std{13} & 1.00\texttimes & & 1926 & 1.00\texttimes & 725\std{37} & 1.00\texttimes \\
& IGD                      & 1298 & 1.00\texttimes & 417\std{22} & 0.98\texttimes & & 1926 & 1.00\texttimes & 711\std{24} & 0.98\texttimes \\
& MSL                      & 1298 & 1.00\texttimes & 416\std{5}  & 0.98\texttimes & & 1926 & 1.00\texttimes & 647\std{50} & 0.89\texttimes \\
& APAO\textsuperscript{pt} & 1298 & 1.00\texttimes & 483\std{34} & 1.14\texttimes & & 1926 & 1.00\texttimes & 743\std{57} & 1.03\texttimes \\
& BEAR                     & 1298 & 1.00\texttimes & 443\std{26} & 1.04\texttimes & & 1926 & 1.00\texttimes & 724\std{47} & 1.00\texttimes \\
\midrule
\rowcolor{ours}
& B-Alive ($B=10$) & 1351 & 1.04\texttimes & 746\std{40} & 1.75\texttimes & & 1962 & 1.02\texttimes & 970\std{77} & 1.34\texttimes \\
\rowcolor{ours}
& B-Alive ($B=20$) & 1366 & 1.05\texttimes & 742\std{58} & 1.74\texttimes & & 1977 & 1.03\texttimes & 956\std{11} & 1.32\texttimes \\
\rowcolor{ours}
\multirow{-3}{*}{Proxy-assisted}
& B-Alive ($B=40$) & 1397 & 1.08\texttimes & 727\std{22} & 1.71\texttimes & & 2008 & 1.04\texttimes & 938\std{16} & 1.29\texttimes \\
\midrule
\multirow{2}{*}{Multi-pass}
& S-DPO                    & 5381  & 4.15\texttimes  & 568\std{48}  & 1.33\texttimes & & 4128  & 2.14\texttimes & 890\std{38}  & 1.23\texttimes \\
& APAO\textsuperscript{pw} & 28685 & 22.11\texttimes & 3836\std{55} & 9.01\texttimes & & 13632 & 7.08\texttimes & 5398\std{733} & 7.45\texttimes \\
\bottomrule
\end{tabular}
\end{table}

\subsection{Speculative Decoding}
\label{app:spec-results}

\Cref{tab:speculative} reports the end-to-end latency of a single request
with $B=20$ on the full test set of every dataset (FP32, one RTX~4090).
Standard and speculative decoding are alternated over three complete
passes, and the speedup is the total standard latency divided by the total
speculative latency, minus one; its standard deviation over the three
passes is at most 0.4\%. The smallest gains occur on Yelp, the largest
corpus.

\begin{table}[H]
\caption{Single-request latency at $B=20$ for standard and speculative
beam decoding. The latter uses $q_\phi$ to draft prefixes for backbone
verification (\cref{app:speculative}). TIGER runs without KV caching.
Llama reuses the prompt KV cache across drafted suffixes.}
\label{tab:speculative}
\centering
\small
\setlength{\tabcolsep}{6pt}
\renewcommand{\arraystretch}{1.05}
\begin{tabular*}{\linewidth}{@{\extracolsep{\fill}}l rrr c rrr@{}}
\toprule
& \multicolumn{3}{c}{\textbf{TIGER}} & & \multicolumn{3}{c}{\textbf{Llama}} \\
\cmidrule(lr){2-4}\cmidrule(lr){6-8}
\textbf{Dataset} & Standard & Speculative & Faster & & Standard & Speculative & Faster \\
& (ms) & (ms) & & & (ms) & (ms) & \\
\midrule
Office  & 64.51 & 48.95 & \textbf{+31.8\%} & & 52.56 & 40.64 & \textbf{+29.3\%} \\
Grocery & 63.87 & 48.78 & \textbf{+30.9\%} & & 53.11 & 42.13 & \textbf{+26.1\%} \\
Beauty  & 64.84 & 49.52 & \textbf{+30.9\%} & & 53.46 & 43.11 & \textbf{+24.0\%} \\
Yelp    & 64.39 & 52.70 & \textbf{+22.2\%} & & 52.69 & 46.14 & \textbf{+14.2\%} \\
\bottomrule
\end{tabular*}
\end{table}

\clearpage
\end{document}